\documentclass[twoside,11pt]{article}

\PassOptionsToPackage{round, authoryear}{natbib}
\usepackage[preprint, nohyperref]{jmlr2e}

\usepackage[T1]{fontenc}
\usepackage[utf8]{inputenc}
\usepackage[english]{babel}

\usepackage{microtype}

\usepackage{amsmath, amssymb, bm, mathtools}

\usepackage[round, authoryear]{natbib}

\usepackage{booktabs}
\usepackage{multirow}

\usepackage{hyperref}
\hypersetup{colorlinks=false, hidelinks}

\newcommand{\cu}[1]{%
	\ifcat\noexpand#1\relax\bm{#1}\else\mathbf{#1}\fi
}

\newcommand{\diff}{\mathop{}\!\mathrm{d}}

\newcommand{\expp}{\mathrm{e}}

\newcommand{\cond}{{\;|\;}}
\newcommand{\condbig}{{\;\big|\;}}
\newcommand{\condBig}{{\;\Big|\;}}

\let\lim\relax
\DeclareMathOperator*{\argmin}{arg\,min\,}  
\DeclareMathOperator*{\lim}{lim\,}  

\DeclareDocumentCommand{\grad}{e{_^}}{%
    \nabla
    \IfValueT{#1}{_{\mkern-3mu #1}}%
    \IfValueT{#2}{^{#2}}%
    \mathopen{}%
}

\DeclareDocumentCommand{\laplace}{e{_^}}{%
    \mathop{\Delta}\nolimits
    \IfValueT{#1}{_{#1}}%
    \IfValueT{#2}{^{\mkern-3mu #2}}%
    \mkern-3mu
}

\newcommand{\expecsym}{\operatorname{\mathbb{E}}}     
\newcommand{\covsym}{\operatorname{Cov}}     
\newcommand{\varrsym}{\operatorname{Var}}     
\newcommand{\diagsym}{\operatorname{diag}}     
\newcommand{\tracesym}{\operatorname{tr}}           

\let\expec\relax
\let\cov\relax
\let\varr\relax
\let\diag\relax
\let\trace\relax

\makeatletter
\newcommand{\expec}{\@ifstar{\@expecauto}{\@expecnoauto}}
\newcommand{\@expecnoauto}{\@ifnextchar_{\@expecnoauto@sub}{\@expecnoauto@nosub}}
\def\@expecnoauto@sub_#1#2{\expecsym_{#1} [#2]}
\newcommand{\@expecnoauto@nosub}[1]{\expecsym [#1]}
\newcommand{\@expecauto}{\@ifnextchar_{\@expecauto@sub}{\@expecauto@nosub}}
\def\@expecauto@sub_#1#2{\expecsym_{#1} \left[ #2 \right]}
\newcommand{\@expecauto@nosub}[1]{\expecsym \left[ #1 \right]}
\newcommand{\expecbig}{\@ifnextchar_{\@expecbig@sub}{\@expecbig@nosub}}
\def\@expecbig@sub_#1#2{\expecsym_{#1} \bigl[ #2 \bigr]}
\newcommand{\@expecbig@nosub}[1]{\expecsym \bigl[ #1 \bigr]}
\newcommand{\expecBig}{\@ifnextchar_{\@expecBig@sub}{\@expecBig@nosub}}
\def\@expecBig@sub_#1#2{\expecsym_{#1} \Bigl[ #2 \Bigr]}
\newcommand{\@expecBig@nosub}[1]{\expecsym \Bigl[ #1 \Bigr]}
\newcommand{\expecbigg}{\@ifnextchar_{\@expecbigg@sub}{\@expecbigg@nosub}}
\def\@expecbigg@sub_#1#2{\expecsym_{#1} \biggl[ #2 \biggr]}
\newcommand{\@expecbigg@nosub}[1]{\expecsym \biggl[ #1 \biggr]}
\newcommand{\expecBigg}{\@ifnextchar_{\@expecBigg@sub}{\@expecBigg@nosub}}
\def\@expecBigg@sub_#1#2{\expecsym_{#1} \Biggl[ #2 \Biggr]}
\newcommand{\@expecBigg@nosub}[1]{\expecsym \Biggl[ #1 \Biggr]}

\newcommand{\cov}{\@ifstar{\@covauto}{\@covnoauto}}
\newcommand{\@covnoauto}{\@ifnextchar_{\@covnoauto@sub}{\@covnoauto@nosub}}
\def\@covnoauto@sub_#1#2{\covsym_{#1} [#2]}
\newcommand{\@covnoauto@nosub}[1]{\covsym [#1]}
\newcommand{\@covauto}{\@ifnextchar_{\@covauto@sub}{\@covauto@nosub}}
\def\@covauto@sub_#1#2{\covsym_{#1} \left[ #2 \right]}
\newcommand{\@covauto@nosub}[1]{\covsym \left[ #1 \right]}
\newcommand{\covbig}{\@ifnextchar_{\@covbig@sub}{\@covbig@nosub}}
\def\@covbig@sub_#1#2{\covsym_{#1} \bigl[ #2 \bigr]}
\newcommand{\@covbig@nosub}[1]{\covsym \bigl[ #1 \bigr]}
\newcommand{\covBig}{\@ifnextchar_{\@covBig@sub}{\@covBig@nosub}}
\def\@covBig@sub_#1#2{\covsym_{#1} \Bigl[ #2 \Bigr]}
\newcommand{\@covBig@nosub}[1]{\covsym \Bigl[ #1 \Bigr]}
\newcommand{\covbigg}{\@ifnextchar_{\@covbigg@sub}{\@covbigg@nosub}}
\def\@covbigg@sub_#1#2{\covsym_{#1} \biggl[ #2 \biggr]}
\newcommand{\@covbigg@nosub}[1]{\covsym \biggl[ #1 \biggr]}
\newcommand{\covBigg}{\@ifnextchar_{\@covBigg@sub}{\@covBigg@nosub}}
\def\@covBigg@sub_#1#2{\covsym_{#1} \Biggl[ #2 \Biggr]}
\newcommand{\@covBigg@nosub}[1]{\covsym \Biggl[ #1 \Biggr]}

\newcommand{\varr}{\@ifstar{\@varrauto}{\@varrnoauto}}
\newcommand{\@varrnoauto}{\@ifnextchar_{\@varrnoauto@sub}{\@varrnoauto@nosub}}
\def\@varrnoauto@sub_#1#2{\varrsym_{#1} [#2]}
\newcommand{\@varrnoauto@nosub}[1]{\varrsym [#1]}
\newcommand{\@varrauto}{\@ifnextchar_{\@varrauto@sub}{\@varrauto@nosub}}
\def\@varrauto@sub_#1#2{\varrsym_{#1} \left[ #2 \right]}
\newcommand{\@varrauto@nosub}[1]{\varrsym \left[ #1 \right]}
\newcommand{\varrbig}{\@ifnextchar_{\@varrbig@sub}{\@varrbig@nosub}}
\def\@varrbig@sub_#1#2{\varrsym_{#1} \bigl[ #2 \bigr]}
\newcommand{\@varrbig@nosub}[1]{\varrsym \bigl[ #1 \bigr]}
\newcommand{\varrBig}{\@ifnextchar_{\@varrBig@sub}{\@varrBig@nosub}}
\def\@varrBig@sub_#1#2{\varrsym_{#1} \Bigl[ #2 \Bigr]}
\newcommand{\@varrBig@nosub}[1]{\varrsym \Bigl[ #1 \Bigr]}
\newcommand{\varrbigg}{\@ifnextchar_{\@varrbigg@sub}{\@varrbigg@nosub}}
\def\@varrbigg@sub_#1#2{\varrsym_{#1} \biggl[ #2 \biggr]}
\newcommand{\@varrbigg@nosub}[1]{\varrsym \biggl[ #1 \biggr]}
\newcommand{\varrBigg}{\@ifnextchar_{\@varrBigg@sub}{\@varrBigg@nosub}}
\def\@varrBigg@sub_#1#2{\varrsym_{#1} \Biggl[ #2 \Biggr]}
\newcommand{\@varrBigg@nosub}[1]{\varrsym \Biggl[ #1 \Biggr]}

\newcommand{\diag}{\@ifstar{\@diagauto}{\@diagnoauto}}
\newcommand{\@diagauto}[1]{\diagsym \left( #1 \right)}
\newcommand{\@diagnoauto}[1]{\diagsym (#1)}

\newcommand{\trace}{\@ifstar{\@traceauto}{\@tracenoauto}}
\newcommand{\@traceauto}[1]{\tracesym \left( #1 \right)}
\newcommand{\@tracenoauto}[1]{\tracesym (#1)}

\makeatother

\newcommand*{\R}{\mathbb{R}} 

\newcommand*{\bbP}{\mathbb{P}}
\newcommand*{\bbQ}{\mathbb{Q}}

\newcommand*{\calA}{\mathcal{A}}

\newcommand*{\calF}{\mathcal{F}}
\newcommand*{\calG}{\mathcal{G}}
\newcommand*{\calH}{\mathcal{H}}
\newcommand*{\calI}{\mathcal{I}}

\newcommand*{\calP}{\mathcal{P}}

\newcommand*{\calY}{\mathcal{Y}}
\newcommand*{\calZ}{\mathcal{Z}}

\let\norm\relax
\DeclarePairedDelimiter{\normbracket}{\lVert}{\rVert}
\newcommand{\norm}{\normbracket}

\let\abs\relax
\DeclarePairedDelimiter{\absbracket}{\lvert}{\rvert}
\newcommand{\abs}{\absbracket}
\newcommand{\absbig}[1]{\bigl \lvert #1 \bigr\rvert}

\newcommand{\radonnikodym}[2]{\frac{\diff #1}{\diff #2}}

\DeclareDocumentCommand{\jacob}{e{_^}}{%
    \mathrm{J}
    \IfValueT{#1}{_{#1}}%
    \IfValueT{#2}{^{#2}}%
    \mathopen{}%
}

\DeclareDocumentCommand{\hessian}{e{_^}}{%
    \mathrm{H}
    \IfValueT{#1}{_{#1}}%
    \IfValueT{#2}{^{#2}}%
    \mathopen{}%
}

\makeatletter
\@ifundefined{thmenvcounter}{}
{%
	\newtheorem{envcounter}{EnvcounterDummy}[\thmenvcounter]
	\newtheorem{theorem}[envcounter]{Theorem}
	\newtheorem{proposition}[envcounter]{Proposition}
	\newtheorem{lemma}[envcounter]{Lemma}
	\newtheorem{corollary}[envcounter]{Corollary}

	\newtheorem{definition}[envcounter]{Definition}
	
	\newtheorem{assumption}[envcounter]{Assumption}
}
\makeatother

\usepackage{dsfont}
\newcommand{\indicator}{\mathds{1}}

\newtheorem{assumption}[theorem]{Assumption}

\usepackage[linesnumbered,lined,ruled,vlined,algo2e]{algorithm2e}
\SetKw{KwForIn}{in}
\SetKwInput{KwInputs}{Inputs}
\SetKwInput{KwOutputs}{Outputs}

\usepackage{lastpage}

\ShortHeadings{Time reversal of Volterra generative diffusion models}{Zhao, Kang, Daems, Opper, and Naesseth}
\firstpageno{1}

\begin{document}

\title{Time reversal of Volterra generative diffusion models}

\author{\name Zheng Zhao \email zheng.zhao@liu.se \\
       \addr Division of Statistics and Machine Learning\\
       Link\"{o}ping University, Sweden
       \AND
       \name Jiayi Kang \email kangjiayi@himis-sz.cn \\
      \addr Hetao Institute of Mathematics and Interdisciplinary Sciences \\
      Shenzhen, Guangdong, China
       \AND
       \name Rembert Daems \email rembert@daems.me \\
       \addr Independent Researcher\\
       \url{https://rembert.daems.me}
       \AND
       \name Manfred Opper \email manfred.opper@tu-berlin.de \\
       \addr TU Berlin, Germany
       \AND
       \name Christian Andersson Naesseth \email christian.a.naesseth@uva.nl \\
       \addr Informatics Institute\\
       University of Amsterdam, Netherlands\\
}

\editor{My editor}

\maketitle

\begin{abstract}
We develop a new time reversal theory for generative diffusion models driven by Gaussian Volterra noising processes, including fractional Brownian motion of arbitrary Hurst index. 
In contrast to prior work, our time reversal is exact and is in closed form. 
We show that any (unconditional) Volterra diffusion model in continuous time is completely described by a standard diffusion model with time transformation and memory integration. 
Moreover, we show the conditional versions of the time reversal also in closed form, in the sense of Doob's transform and Feynman--Kac path potentials, enabling efficient posterior sampling over Volterra path.
\end{abstract}


\section{Introduction}
\label{sec:intro}
Diffusion models have achieved recent prominence in generative sampling~\citep{Song2021scorebased, Ho2020}.
Consider a data distribution $\pi$, a Brownian motion $\mathring{W}$, and a time interval $[0, T]$. 
The goal is to sample from $\pi$. 
The core of generative diffusion models in the simplest setting, consists in constructing a noising process defined by 
\begin{equation*}
    \mathring{X}_t \coloneqq \mathring{X}_0 + \mathring{W}_t, \quad \mathring{X}_0 \sim \pi, \quad t\in[0, T], 
\end{equation*}
and then try to construct a reverse-time process $\mathring{Y}$ such that 
\begin{equation*}
    \mathring{Y}_0 \sim \pi_{\mathrm{ref}}, \quad \mathring{Y}_T \sim \pi, 
\end{equation*}
and that the process $\tau\mapsto\mathring{Y}_\tau$ can be progressively simulated starting from a given reference distribution $\pi_{\mathrm{ref}}$. 
Thanks to this structure, diffusion models can break down a static sampling problem, which is hard, into easier subproblems annealed step by step as a dynamical system. 

The construction of such a reversal $\mathring{Y}$ is not unique. 
The reversal requirements above ask for solving a stochastic process satisfying only two marginal constraints, which gives an ill-posed problem. 
To address this, the canonical construction, in the sense of Anderson--Haussmann--Pardoux~\citep{Haussmann1986}, define the reversal as 
\begin{equation*}
    \mathring{Y}_\tau \coloneqq \mathring{X}_{T -\tau}, \quad \tau \in [0, T], 
\end{equation*}
adapted to the natural filtration $\sigma(\mathring{X}_{T -s}; s\leq \tau)$. 
\citet{Anderson1982} show that the reversal $\mathring{Y}$ can be represented by a semimartingale driven by a Brownian motion adapted to that filtration. 
In the format of It\^{o} stochastic differential equation (SDE), the drift and dispersion can be written down in closed form by matching the forward and reverse infinitesimal generators~\citep{Anderson1982}. 
However, \citet{DeBortoli2021} note that this construction also restricts $\pi_{\mathrm{ref}} = \mathring{\pi}_T$, where $\mathring{\pi}_T$ is the distribution of $\mathring{X}_T$ which is typically intractable except for some large $T$ regimes. 
For arbitrarily given reference $\pi_{\mathrm{ref}}$, the drift of the reversal often has to be computed numerically~\citep{Shi2023, Peluchetti2023}. 
There are weaker reversal constructions as well, in contrast to the canonical construction. 
These constructions usually forgo the path-level constraint $\lbrace \mathring{Y}_\tau = \mathring{X}_{T -\tau} \rbrace_{\tau\in[0,T]}$, and aim to find reversals satisfying marginal-time distributions only, for example, probability flow ordinary differential equations (ODEs), flow matching, and stochastic interpolants~\citep{Albergo2025}.
In this paper, we focus on the canonical construction for a more general class of noising processes.

Standard diffusion models are built on standard Brownian motions and semimartingales. 
The machine learning community recently has seen a growing interest in generative modelling with broader classes of driving noises, such as Poisson~\citep{Chen2023jump}, masked diffusion~\citep{Shi2024masked}, L\'{e}vy and alpha-stable~\citep{Shariatian2025} processes, motivated by their respective use cases. 
In this paper, we are concerned with Volterra noising processes of the form $B_t = \int^t_0 \kappa(t, s) \diff \mathring{W}_s$. 
This construction can be useful when a diffusion model needs to encode memory in time or control the path regularity by choosing a suitable kernel $\kappa$~\citep{Decreusefond2013}. 
This is a broader class with standard Brownian motion as a special case. 
For pedagogical reasons, we first consider fractional Brownian motions, which are a notable class of Volterra processes, and we define the forward-time noising process by
\begin{equation}
    X_t \coloneqq X_0 + B_t, \quad X_0 \sim \pi, \quad t \in[0, T],
\end{equation}
where $B$ is a fractional Brownian motion (fBM)\footnote{Throughout, for notation consistency, we always denote a Volterra process by letter $B$, and a standard Brownian motion by letter $W$.} with Hurst index $H \in(0, 1)$. 
Define the reversal in the Anderson--Haussmann--Pardoux sense by 
\begin{equation}
    Y_\tau \coloneqq X_{T-\tau}, \quad \tau \in [0, T], \quad \calF_\tau^Y \coloneqq \sigma(X_{T-s}; s\leq \tau), 
\end{equation}
where $\calF^Y$ is the (augmented) filtration generated by $Y$. 
The aim of this paper is to show a representation of the reversal $Y$ exactly and explicitly, in a computable format covering the standard Brownian motion special case when $H=1\,/\,2$.
In Definition~\ref{def:admissible-volterra} we will elaborate how the development extends to Volterra processes in general.

However, the technical challenge to find such a representation is that the driving process $B$ is neither Markov nor a semimartingale. 
The standard time reversal theorem~\citep{Anderson1982, Haussmann1986} specifically depends on these two properties, hence it does not apply to the fractional setting. 
In fact, the reversal cannot be exactly represented by any It\^{o} diffusion, although approximations exist~\citep{Nobis2024}. 
The reversal requires a different representation format and proof technique without relying on the Markov and semimartingale properties of the driving noise. 

Seminal work by~\citet{Darses2007, Decreusefond2013} have proved the existence of the reversal $Y$ in general cases. 
Importantly, \citet{Darses2007} have also shown that at the Young regime ($H>1\,/\,2$) the reversal can be decomposed by a drifting process and an fBM driven process, akin to that of a semimartingale. 
\citet{Decreusefond2013} generalised the results to multiplicative noise with non-linear equations. 
However, neither of the two results explicitly derived a closed form formulation of the reversal, and they focused on its existence and structure. 

On the other hand, \citet{Nobis2024} avoided the technical challenge by incorporating approximations. 
More specifically, they project the fractional Brownian motion $B \approx \sum_{j=1}^J \omega_j \, \Upsilon^j$ onto a weighted system of correlated Ornstein--Uhlenbeck processes $\lbrace \Upsilon^j \rbrace_{j=1}^J$, and then they reverse $X_0 + \sum_{j=1}^J \omega_j \, \Upsilon^j$ instead, which is Markov and semimartingale, by applying the canonical time reversal theorem~\citep{Anderson1982}. 
Although they show improvements over existing models empirically, several technical concerns remain. 
Indeed the Markov approximation $\sum_{j=1}^J w_j \, \Upsilon^j$ of the fractional Brownian motion converges to $B$ as $J\to \infty$ in a norm uniform in $[0, T]$~\citep{Carmona1998, Carmona2000, Harms2019affine}, this does not automatically imply the convergence of the approximate reversal representation. 
We hypothesise that the approximate reversal may converge, however, it is nevertheless unclear what it will converge to. 
Apart from the convergence issue, in terms of computation, their fractional models rely on an augmented score which requires training a fractional model specifically, whereas \citet{Jia2026volterra} improved on the work showing that the training can be removed. 
Nevertheless, the existing work largely focus on fractional Brownian motions (fBMs) which are special cases of Volterra processes.

In this paper, we explicitly derive the closed-form representation of the reversal $Y$, not only for fBM but for a broader class of Volterra processes. 
The central gist we take on here, is to specifically leverage the linear Gaussian noising properties of $B$, so as to enable a change-of-filtration approach in classical stochastic calculus~\citep{Yor1997}, and martingale decomposition~\citep{Viens2019}. 
This is also the reason in part why~\cite{Darses2007, Decreusefond2013} have not shown the closed-form solution, since they consider non-linear equations. 
Although our consideration implies that the results do not generalise to non-linear cases, for most generative applications, linear Gaussian noising is a widely used standard setting. 
Our contributions are summarised as follows. 
\begin{enumerate}
    \item We show a closed-form representation of the reversal $Y$ in the sense of~\citet{Anderson1982} driven by a broad class of Volterra processes with flexible kernel choices. 
    \item We show an equivalence between standard diffusion models and Volterra models in continuous time. 
    Specifically, for any desired Volterra generative diffusion model, its marginals and path can be \emph{algebraically} obtained by a time transformation of a standard diffusion model with memory integration. 
    This consequently implies that sampling a data point from a Volterra diffusion model is algorithmically the same as sampling from a standard diffusion model with a Volterra noise scheduler.
    \item Despite this equivalence, Volterra and standard diffusion models differ in practice in discrete time. 
    We develop numerical integrators for Volterra diffusion models and analyse when a Volterra setting is beneficial compared to the standard diffusion model at inference time.
    \item We show the conditional versions of Volterra generative diffusion models also in closed form, in the sense of Doob and Feynman--Kac.
    This enables inference-time sampling of Volterra generative models with likelihood functions on the end points or over the Volterra path. 
    This is an important distinction in contrast to the equivalence for unconditional settings. 
    Sampling a Volterra path with path conditioning is no longer a trivial algebraic operation on top of standard diffusion models.
\end{enumerate}

The rest of the paper is organised as follows. 
In Section~\ref{sec:problem-form} we formulate the problem and introduce necessary premises. 
The main results are given in Section~\ref{sec:main}, especially Theorem~\ref{thm:rev} for the exact time reversal. 
In the same section, we also show how to generalise to Ornstein--Uhlenbeck type of noising, the numerical scheme to simulate the reversal, and the equivalence between diffusion models driven by Volterra noises and standard Brownian noises. 
Section~\ref{sec:cond} extends the exact reversal to conditional diffusion models with main results presented in Theorem~\ref{thm:volterra-fk} and the computational methods thereof.
Experiments are shown in Section~\ref{sec:experiments} followed by discussions. 

\section{Preliminaries and problem formulation}
\label{sec:problem-form}
In this section, we make the settings and the main problem we aim to solve precise. 
Let us begin by recalling the classics of fractional Brownian motion (fBM) which we will use to introduce the definition of Volterra processes. 

\begin{definition}
    \label{def:fbm}
    A zero-mean continuous-time Gaussian process $B$ is said to be an $H$-fractional Brownian motion if $B_0 = 0$ almost surely and the covariance
    \begin{equation}
        \cov{B_t, B_s} = \frac{1}{2}\,\bigl(t^{2 \, H} + s^{2 \, H} - \abs{t-s}^{2 \, H} \bigr) \coloneqq C(t, s),
        \label{equ:fbm-cov}
    \end{equation}
    for all $t>0$, $s>0$. 
    Moreover, it is called a Molchan--Golosov fBM representation if 
    \begin{equation}
        B_t = \int^t_0 K_H(t, s) \diff W_s, \quad t>0,
        \label{equ:fbm-volterra}
    \end{equation}
    where $W$ is a standard Brownian motion, with the Volterra kernel~\citep{Sottinen2017, Jost2006} defined by 
    \begin{equation}
        \begin{split}
            K_H(t, s) &\coloneqq c_H^{1/2}\Bigl[\Bigl(\frac{t \, (t-s)}{s}\Bigr)^{H-\frac{1}{2}} - \Bigl(H-\frac{1}{2}\Bigr) \, s^{\frac{1}{2}-H} \int^t_s r^{H-\frac{3}{2}} \, (r-s)^{H-\frac{1}{2}} \diff r \Bigr], \\
            c_H &= \frac{2 \, H \, \Gamma(\frac{3}{2}-H)}{\Gamma(H+\frac{1}{2}) \, \Gamma(2-2\,H)}.
            \label{equ:molchan-golosov}
        \end{split}
    \end{equation}
\end{definition}

Depending on the choice of the fBM Volterra kernel, properties of fBM may vary. 
The textbook construction is via the Mandelbrot--van Ness kernel which integrates from infinite past time~\citep{Mandelbrot1968}, whereas Molchan--Golosov simplified the representation showing that integrating from $t=0$ as in Equation~\eqref{equ:fbm-volterra} is already sufficient to preserve the defining properties of fBM~\citep{Jost2008connection}.
Another commonly used representation is via Holmgren--Riemann--Liouville kernel~\citep{Levy1953}, which has been exploited by~\citet{Nobis2024}. 
Although the Riemann--Liouville construction has a simpler Volterra kernel than Equation~\eqref{equ:molchan-golosov}, the resulting Volterra process does not define the same object as a standard fBM $B$, and importantly, it loses the stationary increment property $B_t - B_s \sim \mathsf{N}(0, \abs{t - s}^{2\, H})$.
This stationary increment turns out to be a key enablement of establishing exact time reversal for fBMs, as it is a sufficient condition for the following class of processes. 

\begin{definition}[Admissible Volterra process]
    \label{def:admissible-volterra}
    A zero-mean continuous-time Gaussian process $B$ is said to be an admissible Volterra process on $[0, T]$ if its reverse correspondence $\overline{B}_\tau \coloneqq B_T - B_{T - \tau}$ admits a representation
    \begin{equation}
        \overline{B}_\tau = \int^\tau_0 K(\tau, s) \diff \overline{W}_s, \quad \sigma(\overline{B}_s; s\leq\tau) = \sigma(\overline{W}_s; s\leq\tau), \quad \tau \in [0, T],
    \end{equation}
    where $\overline{W}$ is a standard Brownian motion, and the kernel satisfies $\int^\tau_0 K(\tau, s)^2 \diff s < \infty$ for all $\tau\in[0, T]$, and $K(T, s) \neq 0$ and $K(t, s)\, K(T, s) \geq 0$ almost everywhere for all $s < t$. 
\end{definition}

It is immediate that a standard fBM in Definition~\ref{def:fbm} is an admissible Volterra process due to its stationary increments, and its reverse correspondence kernel $K$ happens to be the same as the forward $K_H$. 
The reason is that the stationary increment gives the same covariance functions for $B$ and $\overline{B}$.
A natural question to follow up, is whether there are interesting processes satisfying Definition~\ref{def:admissible-volterra} other than standard fBMs. 
The answer depends on if $B$ is defined explicitly or implicitly. 

For a $B$ with explicitly given forward-time kernel, it is in general hard to find a reverse correspondence $\overline{B}$ satisfying Definition~\ref{def:admissible-volterra}, apart from standard fBMs. 
Notable counter-examples are integrated Wiener processes which are not admissible. 
\citet[][Corollary 3.10]{Jiang2025} characterises conditions when $\overline{B}$ admits a Volterra representation, but it remains challenging to explicitly identify the correspondence's kernel which needs to be used at generative time for sampling. 

However, the class of admissible Volterra process is larger if we instead assign the kernel $K$ explicitly and leave the forward construction of $B$ implied. 
Specifically, choose any suitable $K$ and a Brownian motion $\overline{W}$, \emph{define} $\overline{B}_\tau \coloneqq \int^\tau_0 K(\tau, s) \diff \overline{W}_s$ and then \emph{define} $B_t \coloneqq \overline{B}_T - \overline{B}_{T-t}$.
Then this $B$ is automatically an admissible Volterra process. 
The choice of the kernel is flexible, as long as it satisfies the conditions in Definition~\ref{def:admissible-volterra}.
A notable class of examples other than fBMs is of the form $K(t, s) = \sum_{i=1}^n c_i \, (t-s)^{a_i} \,\expp^{b_i\,(t-s)}$ covering integrated Wiener processes, Riemann--Liouville, Gamma kernels, and their mixtures~\citep{Abi2019}. 
Consequently, as we will show later, the construction of the Volterra generative model is also flexible without having to knowing the forward-time kernels explicitly.
Throughout the paper, we follow this construction, and remark that \emph{the kernel $K$ is given instead of to be identified, so that $B$ is always admissible}. 

\subsection{Problem formulation}
With the established definitions, the problem formulation then is as follows. 
Let $\pi$ be a probability measure on $\R^d$ representing the data distribution satisfying Assumption~\ref{assp:data}.  
Let $B$ be a $d$-dimensional admissible Volterra process with independence on each of its coordinates. 
Define the forward noising process by 
\begin{equation}
    X_t \coloneqq X_0 + B_t, \quad X_0 \sim \pi, \quad t\in[0, T]. 
    \label{equ:fwd}
\end{equation}
where $X_0$ is independent of $B$. 
For simplicity, we for now only formulate the variance-exploding type of noising. 
Section~\ref{sec:ou} will generalise the construction to Ornstein--Uhlenbeck (OU) type of noising $\diff \widetilde{X}_t = \alpha_t \, \widetilde{X}_t \diff t + \beta_t \diff B_t$ which allows for more flexible noise scheduling. 

Based on the noising model in Equation~\eqref{equ:fwd}, the marginal $X_t \sim \int \mathsf{N}(x_0, \varr{B_t}) \diff \pi(x_0)$ and its distribution is denoted by $\pi_t$, where $\varr{B_t}$ stands for the noising variance. 
Note that the distribution $\pi_t$ is the same as that of a standard Brownian motion-driven model but at time $\varr{B_t}$. 
This already shows that, \emph{marginally}, the Volterra model is a time transformation of a standard model, which we will detail and expand on in the path-level relation in the coming main theorem. 

Define the reverse time variable $\tau$ and the reverse process 
\begin{equation}
    Y_\tau \coloneqq X_{T - \tau}, \quad \tau \in [0, T], \quad \calG_\tau \coloneqq \calF^Y_\tau\coloneqq\sigma(Y_s; s\leq \tau),
    \label{equ:rev}
\end{equation}
where $\calG_\tau$ is called the \emph{generative} filtration which encodes all the information needed to drive the reversal $Y$ progressively in the generative time $\tau$. 
The goal is to derive a representation of $Y$ satisfying the usual conditions meaningful for generative sampling, akin to the semimartingale decomposition of standard diffusion processes: The representation should be driven by a drifting process encoding the memory, and a reverse-time ``martingale'' under the filtration $\calG$, and simulating the reverse-time noise should not depend on knowing $X_0$. 

\section{Volterra diffusion model}
\label{sec:main}
The central idea is to rethink the Volterra representation $B_t = \int^t_0 K(t, s) \diff W_s$. 
This linear map representation plainly tells that an fBM is a memorising process driven by a standard Brownian motion which is a Markov martingale. 
It is then natural to hypothesise in a more generalise way, that whether $Y$ can be similarly represented by a Markov semimartingale. 
That is, to find whether there exists a representation
\begin{equation}
    Y_\tau = Y_0 + \int^\tau_0 \mathbf{K}(\tau, s) \diff Z_s, 
    \label{equ:y-hypothesis}
\end{equation}
where $Z$ is a Markov semimartingale in $\calG$, and the kernel $\mathbf{K}$ is to be identified. 
If this form is true, then $Y$ can be represented by a drift term and another Volterra process with respect to a standard Brownian motion due to the linearity of the semimartingale decomposition of $B$.

To proceed, recall the reverse correspondence process
\begin{equation}
    \overline{B}_\tau \coloneqq B_T - B_{T - \tau}, \quad \tau\in[0, T].
\end{equation}
Clearly, $\overline{B}$ is independent of $X_0$. 
As an important example, $\overline{B}$ is again an fBM in Definition~\ref{def:fbm} if $B$ is, since $\expec{\overline{B}_\tau} = 0$ and $\cov{\overline{B}_t, \overline{B}_s} = C(t, s)$. 
The key observation here is $Y_\tau = X_{T- \tau} = X_0 + B_{T-\tau}$, so that $Y_\tau = Y_0 - \overline{B}_\tau$, and that there exists a standard Brownian motion $\overline{W}$ giving the representation
\begin{equation}
    \begin{split}
        Y_\tau &= Y_0 - \int^\tau_0 K(\tau, s) \diff \overline{W}_s, \quad \calF_\tau \coloneqq \sigma(\overline{W}_s; s\leq \tau), \quad \tau \in [0, T], \\
        \calG_\tau &= \sigma(Y_0) \vee \calF_\tau. 
    \end{split}
\end{equation}
This representation is close to the hypothesis in Equation~\eqref{equ:y-hypothesis} but does not verify it, as the Brownian motion $\overline{W}$ is in its own forward-time filtration $\calF$, not in the generative filtration $\calG$ which is larger. 
Under the filtration $\calG_\tau$, the process $\overline{W}_\tau$ is no longer a Brownian motion, since $Y_0 = X_T = X_0 + \overline{B}_T$ contains the future information beyond $\overline{W}_\tau$. 
To address this, we perform a change-of-filtration, and show that $\overline{W}_\tau$ is a $\calG_\tau$-Brownian motion with a drift term, akin to using Girsanov theorem applied to change-of-measure problems. 
This technique is also broadly known as enlargement of filtration~\citep{Yor1997, Jacod1985, Pardoux1986}, where $\calF$ here is enlarged by the initial random variable $Y_0$. 
It remains to identify the drift term, and we arrive at the following intermediate result. 

\begin{lemma}
    \label{lemma:drift-dt}
    For any $\tau \in[0, T)$, define 
    \begin{equation}
        Q_\tau \coloneqq \int^\tau_0 K(T, s) \diff \overline{W}_s, \quad R_\tau \coloneqq \int^T_\tau K(T, s) \diff \overline{W}_s
        \label{equ:m-r}
    \end{equation}
    which split the full noise $\overline{B}_T = Q_\tau + R_\tau$ at time $\tau$. 
    Define 
    \begin{equation}
        Z_\tau \coloneqq Y_0 - Q_\tau = X_0 + R_\tau,
        \label{equ:z}
    \end{equation}
    then for any $0\leq \tau < \tau+\Delta \leq T$, we have 
    \begin{equation*}
        \expecbig{\overline{W}_{\tau+\Delta} - \overline{W}_\tau \cond \calG_\tau} = -\grad\log \rho_\tau(Z_\tau)\int^{\tau+\Delta}_\tau K(T, s) \diff s,
    \end{equation*}
    where $\rho_\tau$ denotes the marginal distribution of $Z_\tau$. 
\end{lemma}
\begin{proof}
    Based on the definition of $Z_\tau$, we have $Y_0 = Z_\tau + Q_\tau$, where the projection $Q_\tau = \expecbig{\overline{B}_T \cond \calF_\tau}$ is $\calF_\tau$-measurable. 
    Then the generative filtration $\calG_\tau = \sigma(Y_0) \vee \calF_\tau = \sigma(Z_\tau) \vee \calF_\tau$ is characterised by $Z_\tau$, sharp, and the driving Brownian motion. 
    Therefore, for any random variable $\Omega$ that is independent of $\calF_\tau$, conditionally on $Z$, we have $\expec{\Omega \cond \calG_\tau} = \expec{\Omega \cond Z_\tau}$. 
    
    The idea is that the increment $\overline{W}_{\tau + \Delta} - \overline{W}_\tau$ and $R_\tau$ are jointly Gaussian distributed, and that we can compute the statistics of $R_\tau$ via Tweedie's formula, so that we can use Gaussian regression to derive for the increment. 
    More specifically, define $\Omega \coloneqq \int^T_\tau \phi(s) \diff \overline{W}_s$ for any test function $\phi$ with $\int^T_\tau \phi(s)^2 \diff s < \infty$. 
    Then $(\Omega, R_\tau)$ is jointly Gaussian, and by the regression formula:
    \begin{equation}
        \begin{split}
            \expec{\Omega} &= 0 = \expec{R_\tau}, \quad \varr{\Omega} =\int^T_\tau \phi(s)^2\diff s, \quad v_\tau\coloneqq \varr{R_\tau} = \int^T_\tau K(T, s)^2 \diff s, \\
            \expec{\Omega \cond R_\tau} &= \expec{\Omega} + \cov{\Omega, R_\tau}\cov{R_\tau}^{-1} (R_\tau-\expec{R_\tau}) \\
            &=\int^T_\tau \phi(s) \, K(T, s) \diff s \, v_\tau^{-1} \, R_\tau.
            \label{equ:v}
        \end{split}
    \end{equation}
    Hence
    \begin{equation}
        \begin{split}
            \expec{\Omega \cond \calG_\tau}=\expec{\Omega \cond Z_\tau} &= \expecbig{\expec{\Omega \cond R_\tau, Z_\tau} \cond Z_\tau} = \expecbig{ \expec{\Omega \cond R_\tau} \cond Z_\tau} \\
            &= \int^T_\tau \phi(s) \, K(T, s) \diff s \, v_\tau^{-1} \expec{R_\tau \cond Z_\tau} \\
            &= -\int^T_\tau \phi(s) \, K(T, s) \diff s \, \grad\log \rho_\tau(Z_\tau),
        \end{split}
        \label{equ:reg-tweedie}
    \end{equation}
    where the last line is given by Tweedie's formula $\expec{R_\tau \cond Z_\tau}$, because $Z_\tau = X_0 + R_\tau$. 
    To recover the result in the lemma, choose $\phi = \indicator_{[\tau, \tau+\Delta]}$ so that $\Omega$ represents the Brownian increment. 
\end{proof}

The splitting in the lemma above draws inspiration from~\citet[][Sec. 2]{Viens2019}, and the lemma tells a few important messages that holds universally for all Gaussian-noised type of generative models. 
The result states that $Z$ is the only statistics needed to decide on the increment $\expecbig{\overline{W}_{\tau+\Delta} - \overline{W}_\tau \cond \calG_\tau}$ in the generative time. 
Moreover, $Z_\tau$ characterises how the data $X_0$ is noised by $R_\tau$, and it can be progressively computed when we know $Y_0$ and $Q_\tau$ which are both $\calG_\tau$-measurable. 
Finally and most importantly, Lemma~\ref{lemma:drift-dt} implies that at small $\Delta\to0$ time, $-\grad\log\rho_\tau(Z_\tau) \, K(T, \tau)$ may be the drift of the Brownian motion under the generative filtration $\calG_\tau$. 
This is formally shown in the following main theorem.

\begin{theorem}[Exact Volterra reversal]
    \label{thm:rev}
    Almost surely for all $\tau\in[0, T]$, 
    \begin{equation}
        \begin{split}
            Y_\tau &= Y_0 - \int^\tau_0 K(\tau, u) \diff W_u + \int^\tau_0 K(\tau, u) \, K(T, u) \, \grad\log\rho_u(Z_u) \diff u, \\
            Z_\tau &= Z_0 - \int^\tau_0 K(T, u) \diff W_u + \int^\tau_0 K(T, u)^2\,\grad\log\rho_u(Z_u) \diff u, \\
            Z_0 &= Y_0= X_T, \quad Z_T=Y_T=X_0. 
            \label{equ:exact-f-rev}
        \end{split}
    \end{equation}
    where $W_\tau$ is a $\calG_\tau$-Brownian motion defined in Equation~\eqref{equ:w-brownian}.
\end{theorem}

\begin{proof}
    Recall $Y_\tau = Y_0 - \int^\tau_0 K(\tau, s) \diff \overline{W}_s$ and $Z_\tau = Y_0 - \int^\tau_0 K(T, s) \diff \overline{W}_s$ from Lemma~\ref{lemma:drift-dt}. 
    We will show the change-of-filtration of $\overline{W}$ such that $\overline{W}$ becomes a $\calG$-Brownian motion and then substitute it into the two representations. 
    To proceed, based on Lemma~\ref{lemma:drift-dt}, define
    \begin{equation}
        \begin{split}
            W_\tau &\coloneqq \overline{W}_\tau + \int^\tau_0\grad\log \rho_s(Z_s) \, K(T, s) \diff s.
            \label{equ:w-brownian}
        \end{split}
    \end{equation}
    To show that $W_\tau$ is a $\calG_\tau$-Brownian motion, by L\'{e}vy's characterisation, it suffices to show that $W_\tau$ is a $\calG_\tau$ local martingale with quadratic variation $\tau$. 
    Lemma~\ref{lemma:app-integratability} implies the integratibility, hence, for the quadratic variation part, it hold straightforwardly, since $\int^\tau_0\grad\log \rho_s(Z_s) \, K(T, s) \diff s$ is of finite variation which does not add upon the quadratic variation of $\overline{W}_\tau$. 
    For the local martingale part, we have
    \begin{equation*}
        \begin{split}
            \expec{W_{\tau+\Delta} - W_\tau \cond \calG_\tau} &= \expecBig{\overline{W}_{\tau+\Delta} - \overline{W}_\tau + \int^{\tau+\Delta}_\tau \grad\log\rho_u(Z_u) \, K(T, u) \diff u \condbig \calG_\tau} \\
            &=  \int^{\tau+\Delta}_\tau K(T, u)\expec{\grad\log\rho_u(Z_u) - \grad\log\rho_\tau(Z_\tau) \cond \calG_\tau} \diff u
        \end{split}
    \end{equation*}
    for any times $0\leq \tau < \tau+\Delta \leq T$. 
    Moreover, it is a well known fact that the reverse-time score process is a martingale~\citep{Daras2023}, and it is also true here: $\grad\log\rho_\tau(Z_\tau)$ is a $\calG_\tau$-martingale. 
    To see this, from Lemma~\ref{lemma:drift-dt}, we have $\expec{R_u \cond \calG_u} = \expec{R_u \cond Z_u} = \expecbig{\int^T_u K(T, s)\diff \overline{W}_s \cond Z_u} = -\int^T_u K(T, s)^2\diff s \, \grad\log\rho_u(Z_u) = -v_u \, \grad\log\rho_u(Z_u)$, thus 
    \begin{equation}
        \begin{split}
            \expec{\grad\log\rho_u(Z_u) \cond \calG_\tau} = \expecbig{ -v_u^{-1}\expec{R_u \cond \calG_u} \cond \calG_\tau } = -v_u^{-1} \expec{R_u \cond Z_\tau}.
            \label{equ:g-z-tweedie}
        \end{split}
    \end{equation}
    Recall that $Z_u = X_0 + R_u$, hence $\expec{R_u \cond Z_\tau} = \expecbig{\expec{R_u \cond R_\tau, Z_\tau} \cond Z_\tau} = \expecbig{\expec{R_u \cond R_\tau} \cond Z_\tau}$. 
    Note that $\cov{R_u, R_\tau} = \int^T_{\max(u, \tau)} K(T, s)^2 \diff s = v_{\max(u, \tau)}$, therefore by Gaussian regression $\expec{R_u \cond Z_\tau} = -v_u \, \grad\log\rho_\tau(Z_\tau)$ for all $u\geq\tau$. 
    Therefore 
    \begin{equation*}
        \expec{\grad\log\rho_u(Z_u) \cond \calG_\tau} = \grad\log\rho_\tau(Z_\tau), \quad u \geq \tau, 
    \end{equation*}
    and $W$ consequently is a martingale, as $\expec{\grad\log\rho_u(Z_u) - \grad\log\rho_\tau(Z_\tau) \cond \calG_\tau} = 0$ almost surely. 
    Hence, $W_\tau$ is a $\calG_\tau$-Brownian motion. 
    Substituting Equation~\eqref{equ:w-brownian} into $Y_\tau = Y_0 - \int^\tau_0 K(\tau, s) \diff \overline{W}_s$ and $Z_\tau = Y_0 - \int^\tau_0 K(T, s) \diff \overline{W}_s$ arrives at the result.
\end{proof}

\begin{figure}[t!]
    \centering
    \includegraphics[width=.99\linewidth]{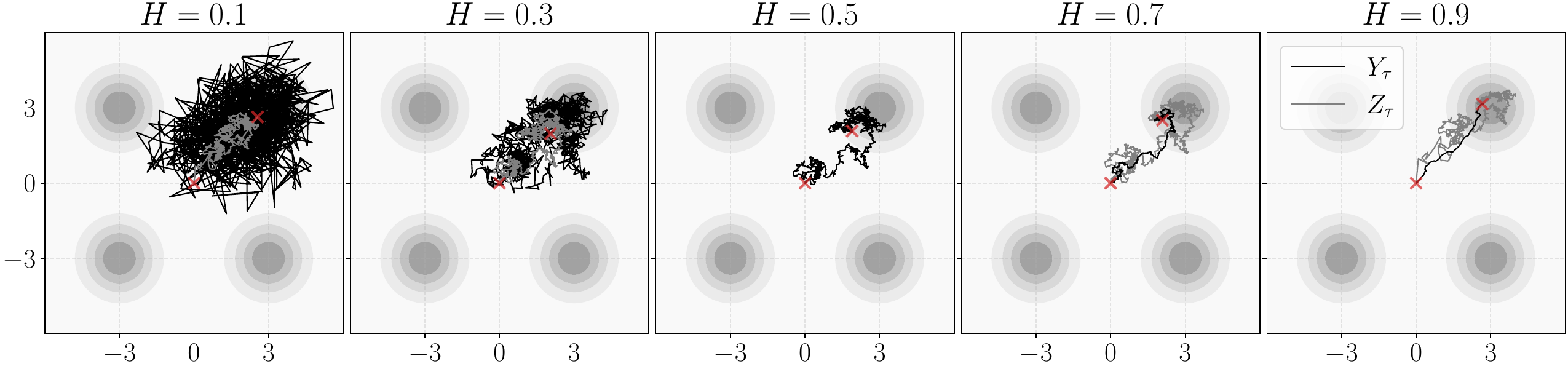}
    \caption{Sample paths from a Volterra diffusion model with Molchan--Golosov kernel at different Hurst $H$ and $T=1$. 
    Contour plots represent a target distribution $\pi$, and all trajectories start from the origin. 
    Note how $Z$ and $Y$ trajectories are pinned equally at initial and terminal times (red cross) from Theorem~\ref{thm:rev}, and how the kernel $K$ changes the path regularity reflected by the transportation cost.}
    \label{fig:sample-paths-demo}
\end{figure}

Theorem~\ref{thm:rev} identifies the exact representation of the reversal $Y$, and we call this system the \emph{Volterra diffusion model}. 
It is worth remarking that we barely made any technical assumptions on the data distribution $\pi$ apart from Assumption~\ref{assp:data}. 
This is in contrast to the usual time reversal conditions which are implicit and hard to verify in practice~\citep{Haussmann1986}. 
The simplification is due to the Gaussianity of the noising model construction, but on the other hand, the theorem does not generalise to non-linear noising cases. 
Crucially, the reversal is indeed of the form in Equation~\eqref{equ:y-hypothesis} with a well-defined stochastic integral
\begin{equation}
    Y_\tau = Y_0 + \int^\tau_0 \mathbf{K}(\tau, s) \diff Z_s, \quad \mathbf{K}(\tau, s) = \frac{K(\tau, s)}{K(T, s)},
    \label{equ:y-z-integration}
\end{equation}
where $Z$ is the semimartingale satisfying the SDE in Equation~\eqref{equ:exact-f-rev} (see Lemma~\ref{lemma:app-markov-z} for the proof of the Markov property of $Z$). 
Thus the Volterra reversal's marginal statistics is completely governed by $Z$, and furthermore, the Volterra path of $Y_\tau$ is also $\sigma(Z_s; s \leq \tau)$-measurable without any other randomness. 
In particular, the initial and the terminal values of $Z$ and $Y$ are almost surely equal. 
This implies that in continuous time, a data sample drawn from such a Volterra model is identical to that of a standard diffusion model. 
The difference lies in the path regularity and intermediate marginals. 
See Figure~\ref{fig:sample-paths-demo} for an illustration. 

\begin{figure}[t!]
    \centering
    \includegraphics[width=.99\linewidth]{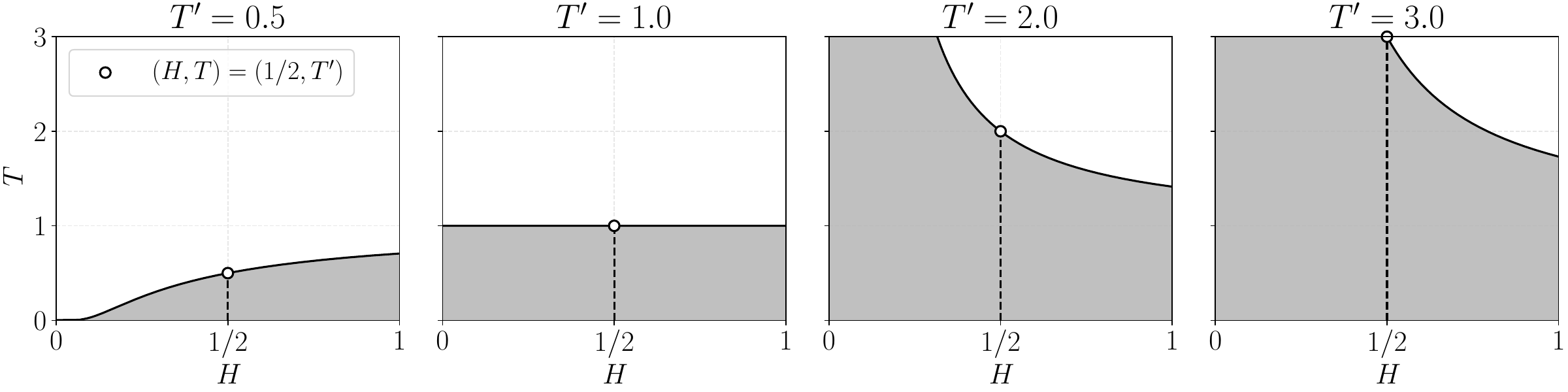}
    \caption{Region (grey and closed boundary) when a standard diffusion model trained at $[0, T']$ can be used by an fBM Volterra diffusion at $[0, T]$. 
    We see that $T'=1$ is an expected turning point: 
    For fixed $T' < 1$, rougher $H$ demands smaller $T$, while for fixed $T' > 1$ it is the other way around. 
    At the widely used setting $T'=T=1$, standard and fBM diffusion models are completely exchangeable in their scores.}
    \label{fig:H-T-region}
\end{figure}

Separate training of a Volterra diffusion model is not always needed, and if so, it is identical to training a standard diffusion model. 
The reason is that the process $Z$ is a standard It\^{o} diffusion model, satisfying an SDE whose forward-time construction is a variance exploding model but with a special noising scheduler given by the kernel $K(T, \cdot)$:
\begin{equation*}
    \diff \mathring{X}_t = K(T, T-t)\diff \mathring{W}_t, \quad \mathring{X}_0\sim \pi, \quad t\in[0, T].
\end{equation*}
Formally, if we aim to construct a Volterra diffusion model on time horizon $[0, T]$, with specified kernel $K$, then the class of pre-trained standard diffusion models that we can reuse is summarised in Corollary~\ref{corrollary:reuse-ve}.
In other words, if a pre-trained diffusion model is given, the corollary states the class of Volterra diffusion models that can be implemented without re-training.  
See also Figure~\ref{fig:H-T-region} for an illustration.

\begin{corollary}
    \label{corrollary:reuse-ve}
    Consider the Volterra diffusion model defined on $[0, T]$ in Theorem~\ref{thm:rev}.
    For any standard variance-exploding diffusion model $\mathring{X}_t = X_0 + \mathring{W}_t$ on $[0, T']$ with score $s(\cdot, t)$ of $\mathring{X}_t$, satisfying $T' \geq v_0$, we have
    \begin{equation}
        \grad\log\rho_\tau(x) = s(x, v_\tau), \quad x\in\R^d, \quad \tau \in [0, T],
    \end{equation}
    with $v_\tau$ defined in Equation~\eqref{equ:v}.
    Moreover, if the Volterra noise $B$ is an fBM with Hurst index $H$, then the condition $T'\geq v_0$ explicates to $\lbrace (H, T)\colon T^{2 \, H} \leq T', H\in(0, 1)\rbrace$.
\end{corollary}
\begin{proof}
    This follows immediately from time transformation of diffusion models~\citep{Karras2022}, and that the predictive variance $v$ is non-increasing~\citep{Sottinen2017}.  
\end{proof}

In other words, the widely adopted EDM scheme~\citep{Karras2022} also extends to a broader class of Gaussian noising, here, the Volterra setting. 
Recall that the EDM framework allows for equivalently transforming between diffusion models within the Brownian motion class (e.g., OU and variance-exploding) using two scaling: time and state. 
The additional step extending the EDM framework to the Volterra class, is to perform the memory integration as in Equation~\eqref{equ:y-z-integration}. 
Importantly, the dependency on the marginal scores is consistently retained in the two classes. 
Therefore, the extension to the Volterra setting does not introduce more computational cost than standard diffusion models in terms of (neural) score evaluations. 
In concurrent work, \citet{Knochenhauer2026} independently obtained the same reversal and the time transformation view for fBM driven diffusion models which are special cases of Volterra diffusion models presented here.
In the next section, we show how to generalise the reversal to the OU Volterra setting, also using the EDM technique. 

\subsection{Extension to Ornstein--Uhlenbeck--Volterra diffusion model}
\label{sec:ou}
In Theorem~\ref{thm:rev} we have established the time reversal of linear Volterra noising of the form $X_t = X_0 + B_t$. 
For practical generative problems, we often need to introduce a noise scheduling (e.g., linear and cosine) for best empirical performance depending on applications. 
Therefore, in this section we generalise the time reversal result for the noising type
\begin{equation*}
    \diff \widetilde{X}_t = \alpha_t \, \widetilde{X}_t \diff t + \beta_t \diff B_t, 
\end{equation*}
where $(\alpha, \beta)$ constitute a pair of scalar noise schedulers. 
The result is as follows.

\begin{proposition}
    \label{prop:ou-reversal}
    Define an OU-Volterra kernel
    \begin{equation}
        \varphi(\tau, s) \coloneqq \Theta(\tau)\,K(\tau, s) - \int^\tau_s K(u, s) \diff \Theta(u), \quad \Theta(\tau) \coloneqq \Phi_{T-\tau}^{-1}\,\beta_{T-\tau}, \quad \Phi_t \coloneqq \expp^{\int^t_0 \alpha_s \diff s},
        \label{equ:ou-volterra-kernel}
    \end{equation}
    and assume that $\int^T_0 \abs{\alpha_s} \diff s < \infty$, $\beta \geq 0$, $\varphi$ satisfies the kernel condition in Definition~\ref{def:admissible-volterra}. 
    Let 
    \begin{equation}
        \widetilde{X}_t = X_0 + \int^t_0 \alpha_s \, \widetilde{X}_s \diff s + \int_0^t \beta_s \diff B_s, \quad t \in [0, T]. 
    \end{equation}
    Then, almost surely for all $\tau \in[0, T]$, $\widetilde{Y}_\tau = \widetilde{X}_{T-\tau}$, and 
    \begin{equation}
        \begin{split}
            \widetilde{Y}_\tau &= \Phi_{T - \tau}\biggl(\Phi_T^{-1}\,\widetilde{Y}_0 - \int^\tau_0 \varphi(\tau, u) \diff \widetilde{W}_u + \int^\tau_0 \varphi(\tau, u) \, \varphi(T, u) \, \grad\log\widetilde{\rho}_u(\widetilde{Z}_u) \diff u \biggr), \\
            \widetilde{Z}_\tau &= \widetilde{Z}_0 - \int^\tau_0 \varphi(T, u) \diff \widetilde{W}_u + \int^\tau_0 \varphi(T, u)^2\,\grad\log\widetilde{\rho}_u(\widetilde{Z}_u) \diff u, \\
            \widetilde{Z}_0 &= \Phi_T^{-1}\,\widetilde{Y}_0= \Phi_T^{-1}\,\widetilde{X}_T, \quad \widetilde{Z}_T=\widetilde{Y}_T=X_0,
            \label{equ:exact-f-rev-ou}
        \end{split}
    \end{equation}
    where $\widetilde{W}$ is a $\widetilde{\calG}$-Brownian motion, and $\grad\log\widetilde{\rho}_\tau$ is the score of $\widetilde{Z}_\tau$. 
    
\end{proposition}
\begin{proof}
    The linear Volterra SDE implies that the solution is
    \begin{equation*}
        \widetilde{X}_t = \Phi_t \, X_0 + \Phi_t \, H_t, \quad H_t \coloneqq \int^t_0 \Phi_s^{-1} \, \beta_s \diff B_s, 
    \end{equation*}
    which is well defined based on the coefficients' assumption. 
    This is the time and state scaled version of Equation~\eqref{equ:fwd}. 
    Similarly applying the EDM transformation~\citep{Karras2022} and repeating the proof in Theorem~\ref{thm:rev} arrives at the result. 
    See Appendix~\ref{app:ou} for details. 
\end{proof}

In the proposition above, the essential difference compared to Theorem~\ref{thm:rev} is by replacing the Volterra kernel $K$ with $\varphi$ which takes the given time transformation into account, and by adding the semigroup $\Phi$ for state scaling. 
The kernel $\varphi$ needs to differentiate the noise scheduler to decompose $\int^t_0\beta_s\diff B_s$, same as in EDM transformations. 
If differentiating the noise scheduler is difficult, it is also possible to differentiate $K$ instead by applying integration-by-parts in the other direction. 
When $K(t, s)= \indicator_{s\leq t}$, the result reduces to the standard OU diffusion models.
However, for some notable Volterra processes, such as Molchan--Golosov fBMs, it may require extensive calculus to obtain $\varphi$ in closed form even for linear noise schedulers, see Appendix~\ref{app:riemann-lin-geo-scheduler} for examples. 

Recall the definition of admissible Volterra process, where the kernel $K$ is specified rather than implied from a given forward noising process. 
The same principle applies to the OU extension too. 
In practice we can directly choose a pair $(\varphi, \Phi)$ and leave the forward construction $(\alpha, \beta)$ implicit, to avoid difficult calculus. 

The analogue of Corollary~\ref{corrollary:reuse-ve} for reusing pre-trained standard OU diffusion models is given in the following statement. 

\begin{corollary}
    \label{corrollary:reuse-ou}
    Consider the OU Volterra diffusion model defined on $[0, T]$ in Proposition~\ref{prop:ou-reversal}, and define $\widetilde{v}_\tau \coloneqq \int^T_\tau \varphi(T, u)^2 \diff u$.
    For any standard OU diffusion models $\diff \mathring{X}_t = \mathring{\alpha}_t \, \mathring{X}_t \diff t + \mathring{\beta}_t \diff \mathring{W}_t$, on $[0, T']$ with score $\mathring{s}(\cdot, t)$ of $\mathring{X}_t$, semigroup $\mathring{\Phi}_t \coloneqq \exp\bigl(\int^t_0 \mathring{\alpha}_u \diff u\bigr)$, and variance $\mathring{v}_t \coloneqq \int^t_0 (\mathring{\Phi}_u^{-1} \, \mathring{\beta}_u)^2 \diff u$, if $\mathring{v}_{T'} \geq \widetilde{v}_0$ then we have
    \begin{equation}
        \grad\log\widetilde{\rho}_\tau(x) = \mathring{\Phi}_{\lambda(\tau)} \, \mathring{s}\bigl(\mathring{\Phi}_{\lambda(\tau)} \, x, \lambda(\tau)\bigr), \quad x\in\R^d, \quad \tau \in [0, T],
    \end{equation}
    where $\lambda \coloneqq \mathring{v}^{-1} \circ \widetilde{v}$ so that $\mathring{v}_{\lambda(\tau)} = \widetilde{v}_\tau$, and $\mathring{v}^{-1}$ is the inverse of $t \mapsto \mathring{v}_t$.
    Moreover, if the Volterra noise $B$ is an fBM with Hurst index $H$, then the condition $\mathring{v}_{T'} \geq \widetilde{v}_0$ explicates to
    \begin{equation*}
        \mathring{v}_{T'} \geq \widetilde{v}_0 = \Theta(T)^2 \, T^{2 \, H} - 2 \, \Theta(T) \int^T_0 C(T, u) \diff \Theta(u) + \int^T_0 \int^T_0 C(u, s) \diff \Theta(u) \diff \Theta(s),
    \end{equation*}
    where $C$ is the fBM covariance function in Definition~\ref{def:fbm}.
\end{corollary}
\begin{proof}
    The same as Corollary~\ref{corrollary:reuse-ve} by matching the marginals. 
    For the fBM case, note that $C(t, s) = \int_0^{\min(t, s)}K(t, u) \, K(s, u) \diff u$.
\end{proof}

\subsection{Numerical scheme}
\label{sec:integrators}
In this section we establish numerical methods for Volterra diffusion models. 
In particular, since the training of a Volterra diffusion model follows the same routine as a standard diffusion model, we here focus on sampling of trained Volterra diffusion models. 
To proceed, define a time partition $0 \eqcolon \tau_0 < \tau_1 < \tau_2 < \cdots < \tau_N\coloneqq T$, and the goal is to numerically sample from the paths $\{(Y_{\tau_i}, Z_{\tau_i})\}_{i=0}^N$ at the partition. 
Recall Theorem~\ref{thm:rev} and write the Volterra diffusion at the time partition with
\begin{equation}
    \begin{split}
        Y_{\tau_i} &= Y_0 + \sum_{j=1}^i \biggl(\int^{\tau_j}_{\tau_{j-1}} -K(\tau_i, u)\diff W_u + \int^{\tau_j}_{\tau_{j-1}} K(\tau_i, u) \, K(T, u) \, \grad\log\rho_u(Z_u) \diff u\biggr), \\
        Z_{\tau_i} &= Z_0 - \int_{0}^{\tau_i} K(T, u) \diff W_u + \int_{0}^{\tau_i} K(T, u)^2 \, \grad\log\rho_u(Z_u) \diff u,
    \end{split}
\end{equation}
where sampling $Z$ is the same as with sampling from a conventional SDE, and sampling $Y$ requires further integrations along the time or along $Z$ as per Equation~\eqref{equ:y-z-integration}. 

The commonly used Euler--Maruyama scheme~\citep{Ascione2024} does not efficiently apply here for a few reasons. 
First and foremost, the Euler--Maruyama integrator requires pointwise evaluations of the kernel $K$, whereas many Volterra kernels contain singularities (e.g., Molchan--Golosov kernel in Definition~\ref{def:fbm} is singular at $K(\cdot, 0)$ and at diagonal).
Although this can be numerically remedied, for instance, with midpoint evaluations instead of left-point, this does not work well with the second problem. 
It has been well known that the Euler--Maruyama integrator suffers from fractional noises especially at the rough regime~\citep{Moritoki2027, Huang2023, Butkovsky2021}. 
Generally, the Euler--Maruyama integrator for SDEs with additive Volterra noise converges either at the same rate or worse than its application for a standard SDE. 
This motivates us to develop a more efficient numerical method tailored to Volterra kernels. 

A more efficient integrator can be developed based on the following observations.
Although the kernel $K$ may admit singularities, the mapping $\phi\mapsto\int K(\cdot, u) \,\phi(u) \diff u$ and the isometry $K\mapsto\int K(\cdot, u) \diff W_u$ are typically finite. 
Moreover, for many Volterra kernels, their variance
\begin{equation}
    V(s, \tau) \coloneqq \int^\tau_0 K(s, u)^2 \diff u, \quad 0\leq \tau\leq s \leq T, \quad v_\tau = V(T, T) - V(T, \tau),
    \label{equ:arbitrary-pred-variance}
\end{equation}
can be computed in closed form and numerically up to machine precision.
See Appendix~\ref{app:molchan-variance-formula} for an important example. 
Hence, for any test integrand $\phi$ we can incorporate the approximation
\begin{equation*}
    \begin{split}
        V_{i,j} &\coloneqq V(\tau_i, \tau_j) - V(\tau_i, \tau_{j-1}), \\
        \int_{\tau_{j-1}}^{\tau_j} K(T, u)^2 \, \phi(u) \diff u &\approx \phi(\tau_{j-1})\, V_{N, j}, \\
        \int_{\tau_{j-1}}^{\tau_j} K(\tau_i, u) \, K(T, u) \, \phi(u) \diff u &\approx \phi(\tau_{j-1}) \, \sqrt{V_{i, j} \, V_{N, j}},
    \end{split}
\end{equation*}
where the last line above is approximated by the Cauchy--Schwartz bound on positive kernels.
In this way, we can integrate the driving noise for $Z$ exactly, and partially exactly for the drift $\int_{\tau_{j-1}}^{\tau_j} K(T, u)^2\,\grad\log\rho_u(Z_u)\diff u \approx V_{N, j} \, \grad\log\rho_{\tau_{j-1}}(Z_{\tau_{j-1}})$ which uses left-point approximation to the score. 
The only error for simulating $Z$ would then be upper bounded by the integration of the non-linear score function, and this can be controlled by the number of score evaluations we are willing to take~\citep{Lu2022}. 
The resulting numerical scheme, which we call Euler--Volterra, is presented in Algorithm~\ref{algo:euler-volterra-lv1}~\citep[cf.][]{Jourdain2025}. 
The algorithm is at the same form of~\citet[][Algo. 2]{Song2021scorebased} but the two are derived based on different principles.
Moreover, when extending the scheme to the OU setting, the two no longer agree, and the Euler--Volterra integrator can still exactly integrates the linear part similar to exponential integrators. 

\begin{algorithm2e}[t!]
    \SetAlgoLined
    \DontPrintSemicolon
    \KwInputs{(Pre-trained) score $s$ as in Corollary~\ref{corrollary:reuse-ve}, and time grid $0 = \tau_0 < \tau_1 < \cdots < \tau_N = T$}
    \KwOutputs{The generative approximate sample path $Y_{0}, Y_{1}, \ldots, Y_{N}$}
    Pre-compute a triangular matrix $\lbrace V_{i, j}\colon i=1,2,\ldots,N, j=1,2,\ldots, i \rbrace $\;
    $Z_0 \gets Y_0 \sim \pi_{\mathrm{ref}} = \int \mathsf{N}(x_0, v_0) \diff \pi(x_0)$ \;
    \For{$k=1, 2, \ldots, N$}{%
        $\epsilon_k \sim \mathsf{N}(0, 1)$\;
        $Z_{k} \gets Z_{k-1} + s(Z_{k-1}, v_{k-1}) \, V_{N, k} - \sqrt{V_{N, k}}\,\epsilon_k$\;
        $Y_{k} \gets Y_0 + \sum_{j=1}^k s(Z_{j-1}, v_{j-1}) \, \sqrt{V_{k, j} \, V_{N, j}} -\sqrt{V_{k, j}} \, \epsilon_j$
    }
    \caption{Euler--Volterra (level 1) for the fractional reversal in Theorem~\ref{thm:rev}}
    \label{algo:euler-volterra-lv1}
\end{algorithm2e}

It is worth remarking that the approximation above does not simulate the driving noise of $Y$ exactly, and its drift approximation also introduces a Cauchy--Schwartz error. 
Thus it is suboptimal for simulating the \emph{path} of $Y$. 
However, intriguingly, the numerically approximated terminal values $Z_{\tau_N} = Y_{\tau_N}$ happens to be equal too, regardless of the path-level approximations to $Y$. 
The almost-sure equivalence $Z_T = Y_T$ in Theorem~\ref{thm:rev} is preserved by the Euler--Volterra scheme which is effectively an optimal integrator if the Volterra intermediate path of $Y$ is not of interest, and up the number of score evaluations that can be afforded. 
If an application does demand an accurate path of $Y$, there are two strategies to proceed from Euler--Volterra. 

One strategy, which we call Euler--Volterra level 2, is to eliminate the introduced Cauchy approximations by computing the predictive covariance 
\begin{equation*}
    \int_{\tau_{j-1}}^{\tau_j} K(\tau_i, s) \, K(\tau_k, s) \diff s, \quad j\leq i, \quad j\leq k.
\end{equation*}
This will enable exact integration of the Volterra driving noise of $Y$ and also the drift of $Y$ up to the score approximation. 
For exposition of the resulting algorithm, see Appendix~\ref{app:euler-volterra-lv2}. 
A caveat is that for some known Volterra kernels their predictive covariances are hardly available in closed form.
Especially for the Molchan--Golosov kernel, we believe that a closed-form of the predictive covariance exists and can be similarly derived following the routine in Appendix~\ref{app:molchan-variance-formula}, but its formula would be too extensive to gain any numerical advantage than merely applying a quadrature approximation. 
In practice, the covariance can be numerically approximated via suitable quadrature methods, such as Gauss--Jacobi and tanh-sinh quadratures for singular kernels~\citep{Davis2007}. 

\subsubsection{Exact Volterra path sampling via reciprocal bridge}
\label{sec:coupling-bridge}
Another strategy to sample a path of $Y$ draws on the fact that $Z$ is a reciprocal Markov bridge of $Y$~\citep{Shi2023}. 
By Theorem~\ref{thm:rev}, $Z$ and $Y$ share exactly the same coupling between the initial $Y_0=Z_0$ and terminal $Y_T = Z_T$, which we denote by $\varGamma$. 
By disintegration~\citep{Leonard2014, Shi2023}, the $Y$ intermediate path measure is $\int \bbP^Y_{\cond 0, T}(y_0, y_T) \diff \varGamma(y_0, y_T)$, where $\bbP^Y_{\cond 0, T}$ stand for the path measure of the Volterra bridge. 
Therefore, sampling a path from $Y$ can be simplified as follows. 
First, draw $(Z_0, Z_T)$ from the reversal, and then sample the Gaussian bridge of the noising process $\lbrace X_t = x_0 + B_t\colon x_0 = Z_T, X_T = Z_0\rbrace$. 
Sampling from a Gaussian bridge can be done exactly at arbitrary time partition with Gaussian regression formula, as long as the Volterra covariance $\cov{\overline{B}_\tau, \overline{B}_s}$ is available, or if it can be progressively simulated based on $K$~\citep[see, e.g.,][]{Gasbarra2007}. 

Therefore, numerically sampling a Volterra \emph{path} $Y$ becomes trivial and it does not always need to simulate Theorem~\ref{thm:rev} with an integrator.
The triviality comes from the fact that the numerical setting here guarantees $Z_{\tau_N} = Y_{\tau_N}$ even with discrete-time approximations, keeping the coupling $(Z_0, Z_{\tau_N})$ and $(Y_0, Y_{\tau_N})$ equal in both continuous and discrete times. 
When another numerical setting is used, the couplings obtained from discrete-time approximations to $Z$ and $Y$ may not be the same, for instance, using Euler--Maruyama naively. 
It then becomes a matter of practical choice whether one should simulate Theorem~\ref{thm:rev} progressively in time or via the reciprocal bridge, due their coupling differences in discrete time. 

However, the triviality from the reciprocal bridge does not always extend to conditional sampling problems. 
When conditioning $Y$ over the entire path, the conditional coupling depends on the Volterra path, and it becomes non-trivial to reuse the couplings of standard diffusion models. 
Progressively simulating the $Y$ reversal in Theorem~\ref{thm:rev} is still needed in this scenario which we will elaborate in Section~\ref{sec:feynman--kac}.

\subsubsection{Analysis of Volterra diffusion model for generative sampling}
\label{sec:numerical-benefit}
Corollaries~\ref{corrollary:reuse-ve} and~\ref{corrollary:reuse-ou} show that any Volterra diffusion model defines a transformation from a standard diffusion model, under a Volterra noise scheduling based on the kernel $K$.
It remains to justify whether such an \emph{implied} noise scheduling is useful for generative sampling. 
However, choosing a suitable noise scheduler for generative sampling is largely an engineering problem and is typically chosen by hand depending on applications. 
Recently, there has been established theoretical results, for instance, \citet{Sabour2024} show an optimal scheduler under Gaussian data, a specific integrator, and deterministic flow models. 
Similarly, \citet[][Thm. 2.2]{Chen2023bound} and~\citet{Hurault2026} also show quantitative bounds to guide choosing a noise scheduler. 
However, the technical conditions in these results do not generalise to the Volterra reversal and our specific Algorithm~\ref{algo:euler-volterra-lv1}. 
As such, in this section, we aim to explicitly identify the conditions when a Volterra scheduler is guaranteed to be better than commonly used schedulers under the Euler--Volterra integrator. 

\paragraph{Settings} In this section only, we consider a data distribution $\pi = \mathsf{N}(m, \gamma)$ with $\gamma>0$ similar to~\citet{Sabour2024, Pierret2025} in order to obtain analytical and conclusive results. 
To compare various noise schedulers, we take on the EDM framework~\citep{Karras2022}, since different schedulers essentially operate on a same diffusion model with different time transforms.
We can then unify different diffusion models sampled by Algorithm~\ref{algo:euler-volterra-lv1} as 
\begin{equation}
    \widehat{Z}_k^\eta = \widehat{Z}_{k-1}^\eta + (v_{k-1}^\eta - v_k^\eta) \, s(\widehat{Z}_{k-1}^\eta, v_{k-1}^\eta) - \sqrt{v_{k-1}^\eta - v_k^\eta} \, \epsilon_k, \quad \widehat{Z}_0^\eta \sim \mathsf{N}(m, \gamma + v_0^\eta),
    \label{label:num-analysis-z}
\end{equation}
where the score $s$ here is that of a standard variance-exploding model which simplifies to $s(x, t) = -(x - m) \, / \, (\gamma + t)$, and $\eta$ stands for any scheduler that defines  a time transformation $\tau\mapsto v^\eta_\tau \coloneqq \int^T_\tau \eta_{T-u}^2 \diff u$, also called as the reverse-time predictive variance previously. 
Throughout, assume that $v_N^\eta < v_{N-1}^\eta < \cdots < v_0^\eta$ so that a trivial $\eta\equiv 0$ scheduler is excluded. 
With a slight abuse of notation, we use subscript $k$ to denote discrete time, for example, $v_k = v_{\tau_k}$, if the context makes no confusion. 
The goal is to compare the estimate $\widehat{Z}_N^\eta$ under different scheduler $\eta$ when evaluating the update in Equation~\eqref{label:num-analysis-z} at uniform time grid. 
Denote the estimate by $\widehat{Z}^\eta_N \sim \mathsf{N}(m, \widehat{\gamma}^\eta_N)$. 
We then show two results as follows. 

\begin{proposition}
    \label{prop:scheduler-compare}
    Consider two standard VE diffusion models $\diff\mathring{X}^g_t = g_t \diff \mathring{W}_t$ and $\diff\mathring{X}_t^f = f_t \diff \mathring{W}_t$ at $t\in[0, T]$ with their schedulers defining $v^g_\tau=\int^T_\tau g_{T-u}^2\diff u$ and $v^f_\tau=\int^T_\tau f_{T-u}^2\diff u$, respectively. 
    Define a maximum ratio $\zeta_f\coloneqq \max_{1\leq k \leq N-1} v^f_{k-1} \, / \, v^f_k$.
    If the last step variances satisfy $v^f_{N-1} + \zeta_f \, \gamma \leq v_{N-1}^g$, then
    \begin{equation*}
        \gamma < \widehat{\gamma}_N^f < \widehat{\gamma}_N^g.
    \end{equation*}
    Moreover, if specifically choosing $f_t = K_H(T, T-t)$ and $g\geq 0$ is non-decreasing, then the above holds when 
    \begin{equation}
        \Bigl(\frac{T}{N}\Bigr)^{2\,H} + \frac{2^{2\,H+1}\,H}{c_H}\,\gamma \leq v^g_{N-1}.
        \label{equ:fractional-better-regime}
    \end{equation}
\end{proposition}
\begin{proof}
    For any scheduler $\eta$, since everything in the Euler step is linear Gaussian, we can derive the variance estimate $\widehat{\gamma}^\eta_N$ explicitly~\citep{Pierret2025}.
    Once the propagation of marginal variances is clear, the work left are routinary calculus. 
    See Appendix~\ref{app:proof-scheduler-compare}. 
\end{proof}

\begin{figure}[t!]
    \centering
    \includegraphics[width=.99\linewidth]{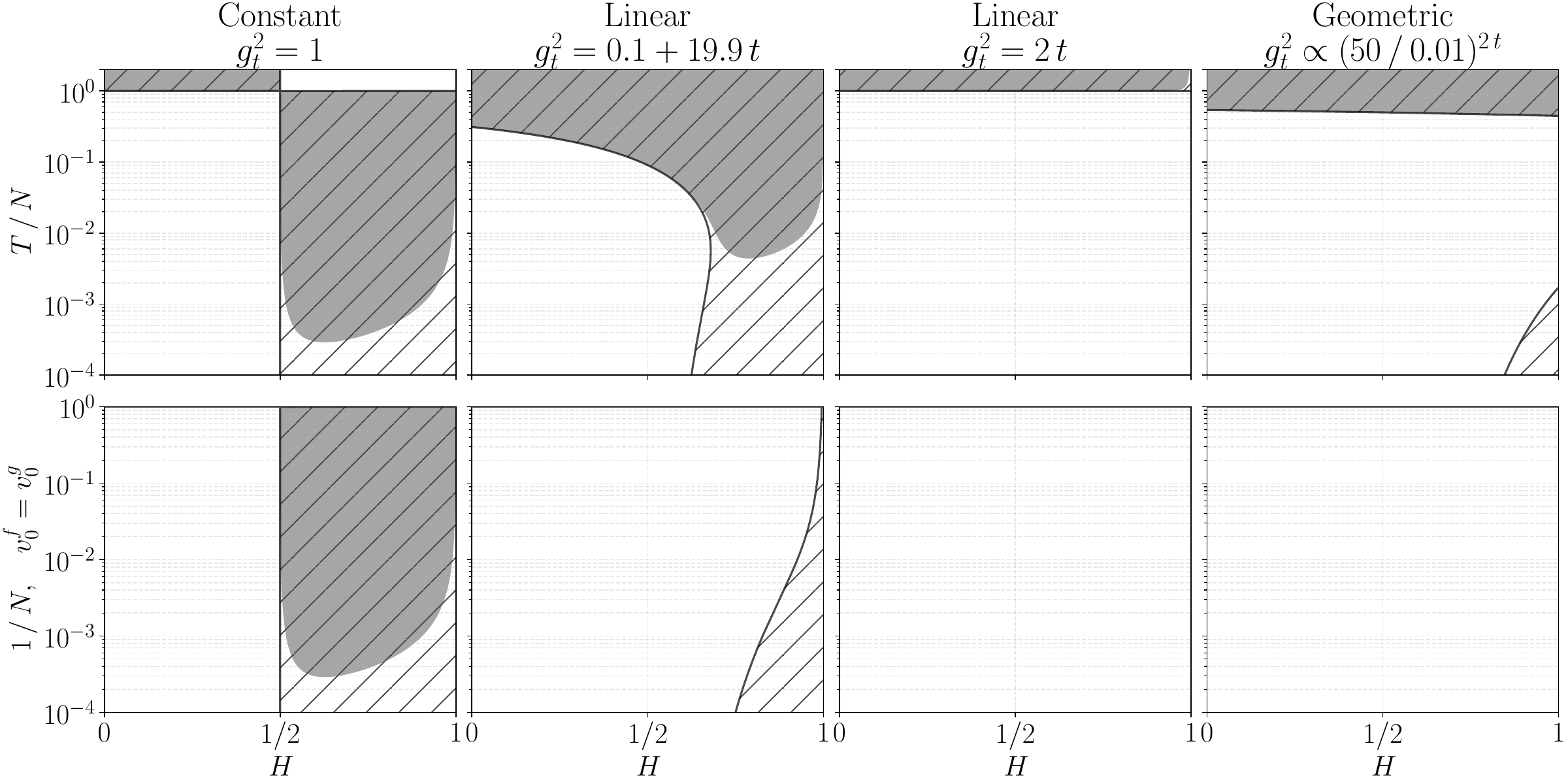}
    \caption{Comparison to four commonly used noise schedulers and the corresponding region in Equations~(\ref{equ:fractional-better-regime}, top row) and~(\ref{equ:fractional-better-regime-better}, bottom row), see Appendix~\ref{app:admissible-region-plot-details} for details. 
        We see that the sufficient region (grey) where the Volterra diffusion model is better is non-empty when compared to popular schedulers, and the region expands as the target variance $\gamma\to0$ (diagonal filled). 
        Moreover, the Volterra model is better at coarse time grid $T\,/\,N$, but at fine grid the rough regime does not improve in general. 
        When two diffusion models share the same initial Gaussian, the sufficient region becomes more empty when compared to linear and geometric schedulers.}
    \label{fig:volterra-vs-other-schedulers}
\end{figure}

The first part of the result above compares any two noise schedulers for standard variance exploding models using the Euler--Volterra integrator~\citep[cf.][Eq. 47]{Song2021scorebased}. 
For a Gaussian target, the error of a noise scheduler $f$ is upper bounded by its maximum slope $\zeta_f$, target variance $\gamma$, and the last step (in generative time) noise level $v_{N-1}^f$, which is 
\begin{equation}
    \widehat{\gamma}_N^f - \gamma \leq v^f_{N-1} + (\zeta_f - 1) \, \gamma.
    \label{equ:integrator-error-bound}
\end{equation}
Therefore, to reduce the error \emph{bound}, an ideal scheduler should aim at small final noising level $v_{N-1}^f$ and a small bounded geometric progression $\lbrace v_{k-1}^f\,/\,v_{k}^f \rbrace$, under constraint $v_0^f \, / \, v_{N-1}^f \leq \zeta_f^{N-1}$.
This is consistent with common practice for noising scheduler design. 

The second part of Proposition~\ref{prop:scheduler-compare} makes a specific comparison between a standard diffusion model and the Volterra diffusion model with fractional kernel. 
For any given arbitrary scheduler $g$, the condition defines a \emph{sufficient} admissible region on $(T, N, H)$ such that the Volterra diffusion model gives less error. 
In general, the region is non-empty especially for $H>1\,/\,2$ with small target variance $\gamma$. 
At the extreme case $\gamma = 0$, the condition simplifies to $(T\,/\,N)^{2\,H} \leq v^g_{N-1}$, meaning that the Volterra diffusion model always improves upon $v^g$ that is polynomial in $T\,/\,N$ of exponent lower than $2\,H$.
This implies that for Gaussian-like data with small variance, the fractional diffusion model at the smooth regime $H>1\,/\,2$ can be provably useful. 
See Figure~\ref{fig:volterra-vs-other-schedulers} for an illustration.

Proposition~\ref{prop:scheduler-compare} has an implicit assumption that the two diffusion models start at their own reference Gaussian with variances $v_0^f$ and $v_0^g$. 
This implies a trivially best scheduler $f \equiv 0$ so that the diffusion model does not move from data distribution. 
For a more useful comparison, we need to choose a common $v^f_0=v^g_0=v_0$, then Equation~\eqref{equ:fractional-better-regime} adapts to
\begin{equation}
    \frac{v_0}{N^{2\,H}} + \frac{2^{2\,H+1}\,H}{c_H}\,\gamma \leq v^g_{N-1},
    \label{equ:fractional-better-regime-better}
\end{equation}
where the fractional kernel is scaled to $f_t = \sqrt{v_0 \, /\, T^{2\, H}}\,K_H(T, T-t)$. 
The illustration is shown at the second row of Figure~\ref{fig:volterra-vs-other-schedulers} where we see that the fractional noise scheduler can only guarantee to better than constant scheduler in common numerical settings. 
This is also empirically reflected by our experiments in Section~\ref{sec:experiments}.

As a remark, for the setting considered here, there exists an optimal scheduler that minimises the actual error in Equation~\eqref{equ:app-integrator-error}, and the scheduler defined by the Volterra diffusion model is unlikely the optimal one.
However, the optimality is specific to the considered target distribution, diffusion model construction, and integrator choice. 
Moreover, the advantage conditions of the fractional diffusion model in Equations~\eqref{equ:fractional-better-regime} and~\eqref{equ:fractional-better-regime-better} are only sufficient ones. 
For general situations the exact optimal scheduler is hard to obtain analytically, since this is an optimisation problem in function space. 
Whether or not a Volterra diffusion model is useful can only be justified empirically in practice.

As suggested by Proposition~\ref{prop:scheduler-compare}, the error in Equation~\eqref{equ:app-integrator-error}, and Figure~\ref{fig:volterra-vs-other-schedulers}, there is often an optimal Volterra parameter setting minimising the error. 
In practice, the choice of the Volterra parameter, such as $H$ for fBM, should be optimised from data~\citep{Benita2025}. 
With a fixed integrator, time partition, and Gaussian approximation to the data distribution $\pi$, one can obtain an approximate  $\widehat{H} = \argmin_{H} \abs{\widehat{\gamma}_N - \gamma}$ via numerical optimisation and in a similar way for multivariate cases and other data distribution approximations. 

\begin{figure}[t!]
    \centering
    \includegraphics[width=.99\linewidth]{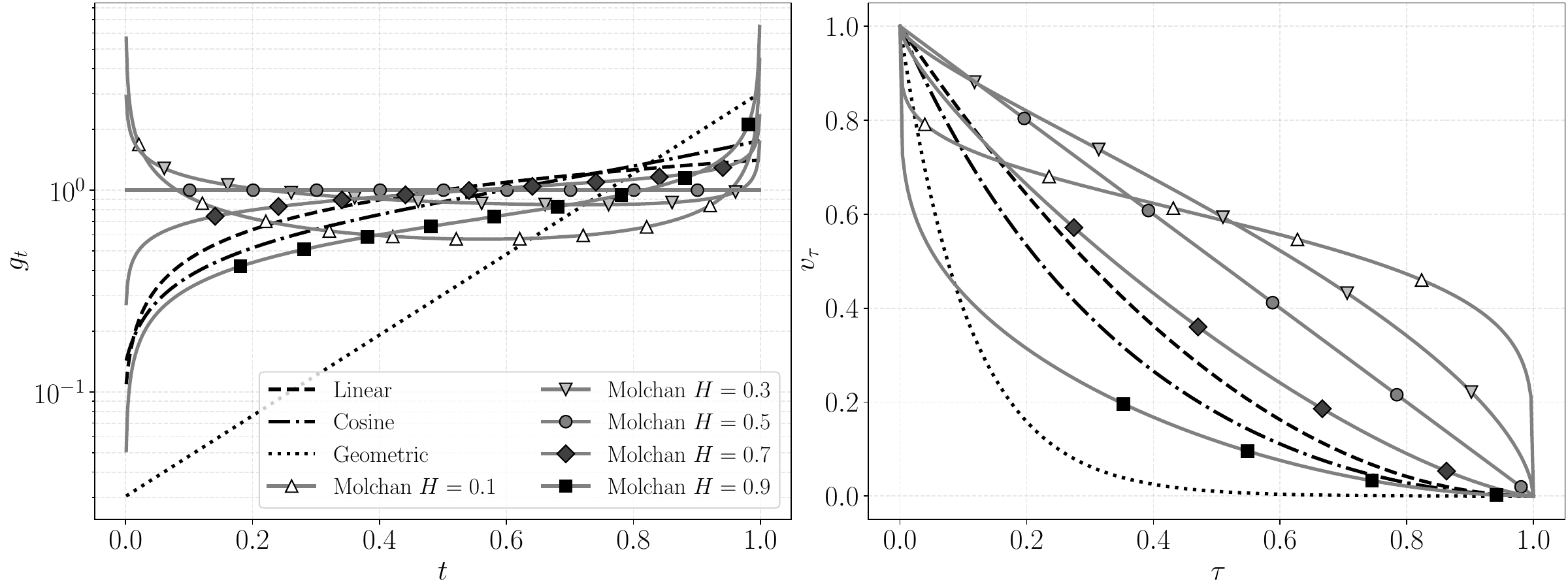}
    \caption{Illustration of schedulers $g$ and their variances $v$. Due to the Molchan--Golosov kernel singularity, their $g$ is truncated numerically near $t=0$ and $t=1$. }
    \label{fig:scheduler-vis}
\end{figure}

\section{Conditional Volterra diffusion models}
\label{sec:cond}
So far we have established the time reversal for Volterra Gaussian process driven diffusion models, targeting a given data distribution $\pi$. 
In many generative applications, we often need to alter the diffusion model path measure in order to satisfy given constraints, and to sample from this conditional measure without re-training a model~\citep{Song2021scorebased, Zhao2024rsta}. 
This has been widely used for class conditioning of images, prompt image alignment, molecule generation~\citep{Kalaivanan2025ESSFlow}, fluid dynamics predictions~\citep{Millard2026}, and many other inverse problems~\citep{Wu2024pnp, Daras2024survey}. 

We begin by the simplest case where the goal is to sample from a posterior distribution $\Pi$ defined by a data likelihood tilting
\begin{equation}
    \radonnikodym{\Pi}{\pi}(x_0) = \frac{r(x_0)}{\ell_r},
\end{equation}
where $r>0$ is a given likelihood function with normalising constant $\ell_r$. 
For a standard diffusion model, sampling from $\Pi$ can be achieved by a Doob's $h$-transform~\citep{Song2021scorebased}, and the same principle also extends to the Volterra setting. 
To see this, define a new noising process 
\begin{equation*}
    X_t = X_0 + B_t, \quad X_0 \sim \Pi, \quad t\in[0, T],
\end{equation*}
where we instead replaced the initial distribution $\pi$ by $\Pi$. 
If we denote by $\bbP^X$ the path measure of $X_{[0:T]}$ when $X_0 \sim \pi$ and denote by $\bbQ^X$ the measure when $X_0\sim \Pi$, then clearly $\diff \bbQ^X \, /\diff \bbP^X(x) = r(x) \, / \, \ell_r$.
Moreover, the crucial observation is that the only information about the initial distribution entering the Volterra reversal is via Tweedie's formula in Equation~\eqref{equ:reg-tweedie}. 
Therefore, the Volterra reversal $Y$ for $\Pi$ is exactly of the same form as in Theorem~\ref{thm:rev}, where just by replacing the unconditional score $\grad\log\rho$ with the conditional one $\grad\log \rho + \grad\log h$, where $h$ here stands for a Doob's $h$-function.
Another important observation is that any likelihood tilting of the Volterra path can be proxied by that of $Z$ which follows immediately from Girsanov theorem, since the tilting only takes effect at the shared terminal $X_T = Z_T = X_0$.
A formal statement is given as follows. 

\begin{corollary}
    \label{corollary:doob}
    Let $D>0$ be a $(\bbP, \calG)$-martingale on $[0, T]$, $\expec_\bbP{D_0} = 1$, $\diff D_\tau = -D_\tau \, \theta_\tau \diff W_\tau$ with $\int_0^{T} \theta_s^2 \diff s < \infty$ $\bbP$-a.s. for an adapted process $\theta$. 
    Define a transformed measure by $\radonnikodym{\bbQ}{\bbP}|_{\calG_{T}} = D_{T}$, then $\bbQ$-a.s. 
    \begin{equation}
        \begin{split}
            Z_\tau &= Z_0 - \int^\tau_0 K(T, s) \diff W_s^\bbQ + \int^\tau_0 K(T, u)\, [K(T, u) \, \grad\log\rho_u(Z_u) + \theta_u] \diff u, \\
            Y_\tau &= Y_0 - \int^\tau_0 K(\tau, s) \diff W_s^\bbQ + \int^\tau_0 K(\tau, u) \,[ K(T, u)\,\grad\log\rho_u(Z_u) + \theta_u] \diff u,\\
            Z_0 &= Y_0= X_T, \quad Z_T=Y_T=X_0,
        \end{split}
    \end{equation}
    where $W^\bbQ_\tau = W_\tau + \int^\tau_0 \theta_s \diff s$ is a $(\bbQ, \calG_\tau)$-Brownian motion. 
\end{corollary}
\begin{proof}
    This follows from textbook result by applying Girsanov on $D$ which gives $W^\bbQ$~\citep[see, e.g.,][Thm. 8.9.4]{Kuo2006Book}. 
    Substituting $W=W^\bbQ-\int\theta_s\diff s$ back to Theorem~\ref{thm:rev} concludes the result.
\end{proof}

It is important to remark that the corollary above uses the same $W$ in Theorem~\ref{thm:rev}, hence a prefactor $K(T, \cdot)$ usually appears when obtaining the quadratic variation process $\int \theta_s \diff s$ using $Z$.
As an example, for the likelihood tilting case, define the Doob' $h$-function and the associated martingale by
\begin{equation}
    h_\tau(z) \coloneqq \expec_\bbP{r(X_0) \cond Z_\tau = z}, \quad D_\tau = \frac{\expec_\bbP{r(X_0) \cond \calG_\tau}}{\ell_r}, \quad \ell_r \coloneqq \expec_\bbP{r(X_0)}.
\end{equation}
Recall the proof of Lemma~\ref{lemma:drift-dt} about how $Z_\tau$ summarises $\calG_\tau$, we have $\expec_\bbP{r(X_0) \cond \calG_\tau} = \expec_\bbP{r(X_0) \cond Z_\tau} = h_\tau(Z_\tau)$.
Applying It\^{o}'s formula on the resulting $D$ gives
\begin{equation*}
    \diff D_\tau = -D_\tau \, K(T, \tau) \,\grad\log h_\tau(Z_\tau) \diff W_\tau, 
\end{equation*}
with $\theta_\tau = K(T, \tau) \,\grad\log h_\tau(Z_\tau)$, where $K(T, \cdot)$ scales the conditional score as a scheduler. 

There are other interesting conditioning cases other than tilting the data distribution. 
One useful case is pinning at a fixed point like in Doob's diffusion bridge. 
This asks for a posterior measure $\bbQ = \bbP(\cdot \cond X_0 = x_0)$, and applying Corollary~\ref{corollary:doob} on $[0, T)$ will recover the standard Gaussian bridge~\citep{Gasbarra2007} in reverse time. 

\subsection{Feynman--Kac Volterra path tilting}
\label{sec:feynman--kac}
Corollary~\ref{corollary:doob} covers the cases when conditioning of Volterra diffusion model happens at terminal times $\tau=0$ and/or $\tau=T$. 
Because of the equivalence $Z_0 = Y_0= X_T$ and $Z_T=Y_T=X_0$ at the construction level, any such tilting on the Volterra $Y$ can be achieved via tilting on $Z$ which is a standard diffusion process. 
Until this point, the Volterra diffusion model had not much difference compared to any standard diffusion model from the generative sampling perspective, because so far the Volterra path has not been explicitly exploited for sampling a data point (see also Section~\ref{sec:coupling-bridge}). 
In Section~\ref{sec:integrators} we have explained that although the two models are ``equivalent'' in continuous time, they are different through the lens of Volterra noise scheduling, and the scheduling makes practical differences at discrete-time simulations. 

However, when the Volterra path is indeed of interest, it becomes non-trivial to obtain its posterior representation in closed-form simply via the $Z$ surrogate. 
Especially, the exact coupling-bridge sampling method in Section~\ref{sec:coupling-bridge} breaks, since obtaining the coupling itself depends on the Volterra path. 
An important such scenario is Feynman--Kac path tilting, where a change-of-measure depends on the entire path rather than several marginal points. 
In the generative sampling context, this has been largely utilised for guiding diffusion models by prescribed path flows~\citep{Skreta2025, Albergo2025NETS, Kalaivanan2026interacting}.
On the application side, tiling the Volterra path becomes especially useful when $\tau$ represents physical time. 
As notable examples, \citet{Nobis2025} apply a Schr\"{o}dinger bridge with fractional path for protein prediction, and the classical results by~\citet{Gatheral2018} show that high-frequency finance data are rough.

In this section, we extend the Feynman--Kac formula of standard diffusion models to Volterra paths. 
We will show a closed-form solution of the tilted Volterra path represented by a reverse-time differential equation. 
Consequently in practice, one can then develop computational approximations to the closed-form solution as a proposal process to sample from the Feynmann--Kac target with sequential Monte Carlo samplers~\citep{ChopinBook2020, DelMoral2004, Naesseth2019}.

For pedagogy, let us begin by recalling the classical Feynman--Kac formula for a standard diffusion model $Z$. 
Consider two \emph{given} potential functions $\psi\colon[0, T]\times \R^d\to\R$ and $\phi_T\colon\R^d\to\R_{>0}$ which take effect on the path and terminal point, respectively. 
The Feynman--Kac formula~\citep[][Thm. 11.4.1]{Kuo2006Book} establishes that 
\begin{equation}
    E_\tau\coloneqq \exp\biggl(-\int^\tau_0 \psi_s(Z_s) \diff s\biggr)\,\phi_\tau(Z_\tau)
\end{equation}
is a $(\bbP, \calG)$-martingale with $\phi_\tau(z) = \expecbig_\bbP{\exp\bigl(-\int^T_\tau\psi_s(Z_s) \diff s\bigr)\,\phi_T(Z_T) \cond Z_\tau =z}$.
This defines a transformation of measure $\radonnikodym{\bbQ}{\bbP}|_{\calG_T} = E_T \,/\expec_\bbP{E_T}$, and for all $\tau \in[0, T]$ the process 
\begin{equation}
    W_\tau^E \coloneqq W_\tau + \int^\tau_0 K(T, u) \grad\log\phi_u(Z_u)\diff u
\end{equation}
is a $(\bbQ, \calG_\tau)$-Brownian motion.
The posterior SDE under $\bbQ$ will then contain an additional drift involving $\phi$. 
This is a straightforward extension of Corollary~\ref{corollary:doob}, where the essential change is replacing the harmonic condition by Feynman--Kac $\partial_\tau \phi_\tau + \calA_\tau\phi_\tau = \psi \, \phi$, where $\calA$ stands for the infinitesimal generator of $Z$.
As an example, setting $\psi = 0$ and $\phi_T = r$ recovers the likelihood tilting case, and setting $\psi_\tau \propto K(T, \tau)^2 \, \norm{\grad\log\rho_\tau}_2^2$ leads to an annealing case of~\citet{Skreta2025}. 

Now we aim to develop a similar theory when applying the potentials $\psi$ and $\phi$ on Volterra $Y$. 
However, due to $Y$ being non-Markov and non-semimartingale, it becomes difficult to find a martingale that characterises the desired change-of-measure. 
The typical It\^{o}--Girsanov approach, as in the above, will not work. 
A natural extension is via Cameron--Martin theorem which deals broadly with Gaussian processes~\citep{Nualart2006}, as in, for a standard Gaussian random variable $X\in\mathsf{N}(0, 1)$ we have $\expec{f(X + \mu)} = \expec{f(X)\exp(\mu\,X - \mu^2/2)}$. 
Indeed, the seminal work by~\citet{Decreusefond1999} shows that a new fBM can be obtained by adding a drift to an old fBM, akin to Girsanov, but this does not extend to $Y$ which is not itself an fBM but is driven by it. 

The approach we follow is by specifically exploiting $Y$'s linearity $\overline{W} \mapsto Y_0 + \int^\tau_0 K(\tau, s) \diff \overline{W}_s$ as in Theorem~\ref{thm:rev}, and the $\exp(-\int \cdots)$ structure (i.e., logsumexp at discrete time partition) of the derivative. 
This will allow us to apply the Clark--Ocone formula~\citep[][Prop. 1.3.14]{Nualart2006} which identifies the drift of the change-of-measure on $\overline{W}$.
The heart of the formula is integration-by-parts using Malliavin differentiation. 
However, to avoid technical complications from Malliavin and infinite-dimensional calculus, we instead apply Stein's lemma (Appendix~\ref{app:feynman-kac}) which is the finite-dimensional analogue of the integration-by-parts formula used in Clark--Ocone. 
The formal result is as follows. 

\begin{theorem}
    \label{thm:volterra-fk}
    Assume that $\psi$ and $\phi$ are continuously differentiable, bounded from below, and their gradients $\abs{\grad\psi}, \abs{\grad\phi}$ are bounded from above. 
    Define the change of measure
    \begin{equation}
        \radonnikodym{\bbQ}{\bbP}\Big|_{\calG_T} \coloneqq \frac{\Lambda}{\expec_\bbP{\Lambda}}, \quad \Lambda \coloneqq \exp\biggl(-\int^T_0 \psi_s(Y_s) \diff s\biggr)\,\phi_T(Y_T), \quad \expec{\Lambda}< \infty.
    \end{equation}
    Then $W^\Lambda_\tau \coloneqq \overline{W}_\tau + \int^\tau_0 \Psi_s \diff s$ is a $(\bbQ, \calG_\tau)$-Brownian motion with 
    \begin{equation}
        \Psi_s \coloneqq \expecbigg_\bbQ{K(T, s) \, \bigl(\grad\log\rho_T(Z_T) + \grad\log \phi_T(Y_{T})\bigr) - \int^{T}_s K(u, s) \, \grad\psi_u(Y_u) \diff u \condBig \calG_s}.
    \end{equation}
    Consequently, 
    \begin{equation}
        \begin{split}
            Y_\tau &= Y_0 - \int^\tau_0 K(\tau, s) \diff W^\Lambda_s + \int^\tau_0 K(\tau, s) \, \Psi_s \diff s, \\
            Z_\tau &= Z_0 - \int^\tau_0 K(T, s) \diff W^\Lambda_s + \int^\tau_0 K(T, s) \, \Psi_s \diff s, 
        \end{split}
    \end{equation}
    for all $\tau\in[0,T]$, $\bbQ$-a.s, where $\rho_T$ denotes the distribution of $Z_T$. 
\end{theorem}
\begin{proof}
    See Appendix~\ref{app:proof-volterra-fk}. 
\end{proof}

The importance of the theorem above is that it establishes the exact posterior distribution with the Volterra diffusion model as the prior and the path potential $\Lambda$ as the likelihood. 
The core difference compared to the previous Doob's $h$-transform is the additional memory term $\int^{T}_s K(u, s) \, \grad\psi_u(Y_u) \diff u$ which predicts the future path potential based on $\calG_s$. 
Otherwise, settings $\psi = 0$ recovers Corollary~\ref{corollary:doob} with $\phi_T$ here characterising a Doob's $h$-function for terminal point tilting.

In practice, the conditional expectation $\Psi$ can hardly be solved in closed form, but it informs us how to form effective approximations to efficiently sample from the posterior at inference time. 
A straightforward approach, is by applying Jensen so that
\begin{equation*}
    \Psi_s \approx K(T, s) \bigl(\grad\log\rho_T(\expec{Z_T \cond \calG_s}) + \grad\log \phi_T(\expec{Y_{T} \cond \calG_s})\bigr) - \int^{T}_s K(u, s) \, \grad\psi_u(\expec{Y_u \cond \calG_s}) \diff u,
\end{equation*}
where note that the expectations are taken on $\bbQ$. 
This gives rise to the Volterra analogue to the classical DPS method~\citep{Chung2023diffusion}, where not only the Tweedie's prediction for end-points is needed, but also a prediction for the future mean path of $Y$. 
In the following section, we elaborate on the computational aspect of the Feynman--Kac tilting.

\subsubsection{SMC sampling of Feynman--Kac tilted Volterra diffusion model}
\label{sec:smc-volterra}
Sequential Monte Carlo (SMC) samplers are the natural technique to sample tilted diffusion models~\citep{Wu2023TDS, Zhao2024rsta}. 
Compared to other common techniques such as DPS which are biased, SMC give statistical guarantees in large ensemble, and it exploits the sequential structure of diffusion models. 
In this section, we develop computational methods to sample from the path-tilted Volterra diffusion model using SMC. 

There are two challenges to apply an SMC sampler for Volterra diffusion models. 
The first and foremost, is that the process $Y$ is non-Markov while SMC samplers works more efficiently with Markovian structures. 
The second and as in most SMC applications, is to construct good proposals for efficient sampling. 
We begin by the simplest bootstrap version, and show how we can construct a Markov proposal for $Y$ to enable SMC sampling. 
Recall Theorem~\ref{thm:rev} and Algorithm~\ref{algo:euler-volterra-lv1}:
\begin{equation}
    \begin{split}
        Z_{k} &= Z_{k-1} + s(Z_{k-1}, v_{k-1}) \, V_{N, k} - \sqrt{V_{N, k}}\,\epsilon_k, \quad \epsilon_k \sim \mathsf{N}(0, 1),\\
        Y_{k} &= Y_0 + \sum_{j=1}^k s(Z_{j-1}, v_{j-1}) \, \sqrt{V_{k, j} \, V_{N, j}} -\sqrt{V_{k, j}} \, \epsilon_j \\
        &= Z_0 + \sum_{j=1}^k \sqrt{V_{k, j} \, /\, V_{N, j}} \, (Z_j - Z_{j-1}),
    \end{split}
\end{equation}
where we again shorthand $Z_k$ as the discrete-time approximation to $Z_{\tau_k}$ for simplicity.  
Indeed the recursion $(Z_{k-1}, Y_{k-1}) \mapsto (Z_{k}, Y_{k})$ is not Markov, but the chain $Z_{k-1} \mapsto Z_k$ is, and the potential is a deterministic functional of the history of $Z$. 
We can thus obtain the filtering posterior for $Z$ instead and then push forward to $Y$. 
Based on this, define the Feynman--Kac model~\citep{ChopinBook2020} by
\begin{equation}
    \bbQ_N(z_{0:N}) \propto \mu_0(z_0) \prod_{k=1}^N \mu_k(z_k \cond z_{k-1}) \, G_k(z_{0:k}),
\end{equation}
where $\mu_0$ is the initial distribution of $Y_0=Z_0$, $\mu$ is the Markov proposal, and $G$ is the potential.
This construction is different from conventional formulae, in the way that the potential depends on the path~\citep{DelMoral2004, Singhal2025} rather than two points (e.g., $G_k(z_k, z_{k-1})$).  
To make the Feynman--Kac model steer to the actual target posterior model at discrete time, set
\begin{equation*}
    \bbQ_N(u_{0:N}) \propto \mu_0(u_0) \prod_{k=1}^N \mathsf{N}(z_k \cond z_{k-1}) \times 
    \begin{cases}
        \exp(-\psi_k(Y_k) \, (\tau_k-\tau_{k-1})), & 1\leq k < N, \\
        \exp(-\psi_N(Y_N) \, (\tau_N-\tau_{N-1}))\,\phi_N(Y_N), & k=N,
    \end{cases}
\end{equation*}
where we have a degree of freedom to choose the pairs $\lbrace (\mu_k, G_k) \rbrace_{k=1}^N$, see, for examples, \citet{Wu2023TDS, Cardoso2024monte, Zhao2025B0SMC}. 
The simplest bootstrap version chooses
\begin{equation*}
    \mu_k(z_k \cond z_{k-1}) = \mathsf{N}(z_k \cond z_{k-1}) = \mathsf{N}(z_k; z_{k-1} + s(Z_{k-1}, v_{k-1}) \, V_{N, k}, V_{N, k}),
\end{equation*}
and the same $G_k$ as above. 
The resulting method is shown in Algorithm~\ref{algo:fk-bootstrap}. 
However, the bootstrap construction often suffers from particle degeneracy problem, which can become even worse here since the potential depends on the entire path. 
In Appendix~\ref{app:fk-computation} we propose better approximations of $\Psi$, especially the one resembling the classical DPS method~\citep{Chung2023diffusion, Wu2023TDS}. 

In terms of computational cost, the Volterra diffusion model with path tilting remains the same as that of standard diffusion models, since they share the same number of score evaluations. 
However, the Volterra Feynman--Kac tilting incurs a memory cost of $O(N)$ to store the path which cannot be avoided based on construction. 

\section{Experiments}
\label{sec:experiments}
In this section we conduct numerical experiments to illustrate and give insights on Volterra diffusion models. 
We first focus on analysing the convergence of the developed numerical scheme Euler--Volterra, and investigate how it performs for different Volterra kernels and generative sampling problems. 
We then apply Volterra diffusion models for generative sampling and investigate whether the Volterra setting is beneficial from the noise scheduler perspective. 
In particular, we test the two distinct use cases of Volterra construction for generative sampling: treat the Volterra kernel purely as a noise scheduler or replace the driving Brownian motion by a Volterra process. 
Our implementations are publicly available at \url{https://github.com/zgbkdlm/vdiff}.

\begin{figure}[t!]
    \centering
    \includegraphics[width=.99\linewidth]{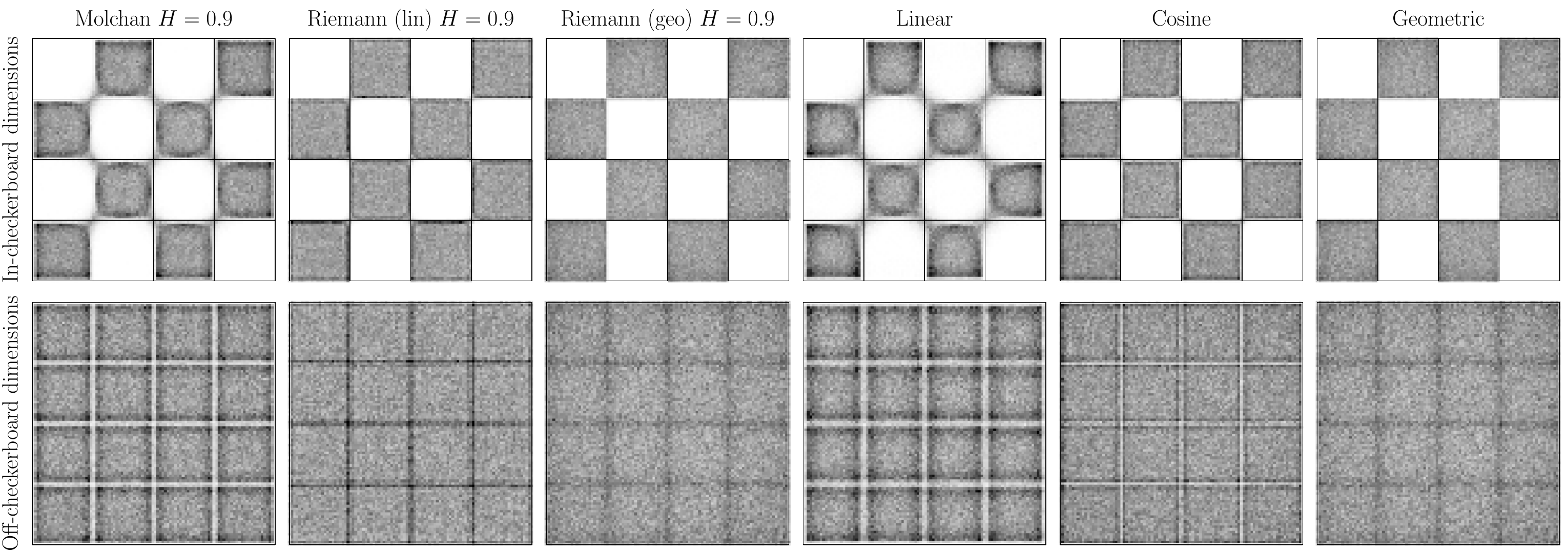}
    \caption{2D histogram of checkerboard samples, generated by Euler--Volterra integrator with $N=64$ under different settings. 
    Due to the product structure of the checkerboard distribution, an ideal sampler should recover a checkerboard at the first row, and a flat square uniform distribution at the second row. }
    \label{fig:checkerboard-demo}
\end{figure}

Throughout, we focus on a synthetic checkerboard data model $\pi$ (see Figure~\ref{fig:checkerboard-demo} for illustration) with $d=128$, similarly as in~\citet{Albergo2025, Lipman2023flow}. 
This model is useful to see if a generative sampler can preserve the checkerboard fine sharp details and to measure the distribution error overall. 
The diffusion time is fixed by $T=1$ with discrete time partition $0=\tau_0<\tau_1 <\cdots < \tau_N=T$ and a Gaussian reference to initialise generative sampling. 
We use the sliced Wasserstein distance (SWD) and total variation metrics to measure the errors. 
The model definition and settings are given in Appendix~\ref{app:checkerboard}. 

\subsection{Integrators for Volterra path sampling}
\label{sec:exp-integrators}
We first investigate whether the Euler--Volterra (level 1) integrator improves over baseline integrators, especially those using at most one score evaluation at each time step, for instance, Euler--Maruyama and DDPM. 
We fix the reversal SDE with a Molchan--Golosov kernel and vary the Hurst setting $H$. 
To compute the error, we sample 10,000 independent true paths of $Y$ and compare to the approximate sample paths using SWD. 

\begin{figure}[t!]
    \centering
    \includegraphics[width=.99\linewidth]{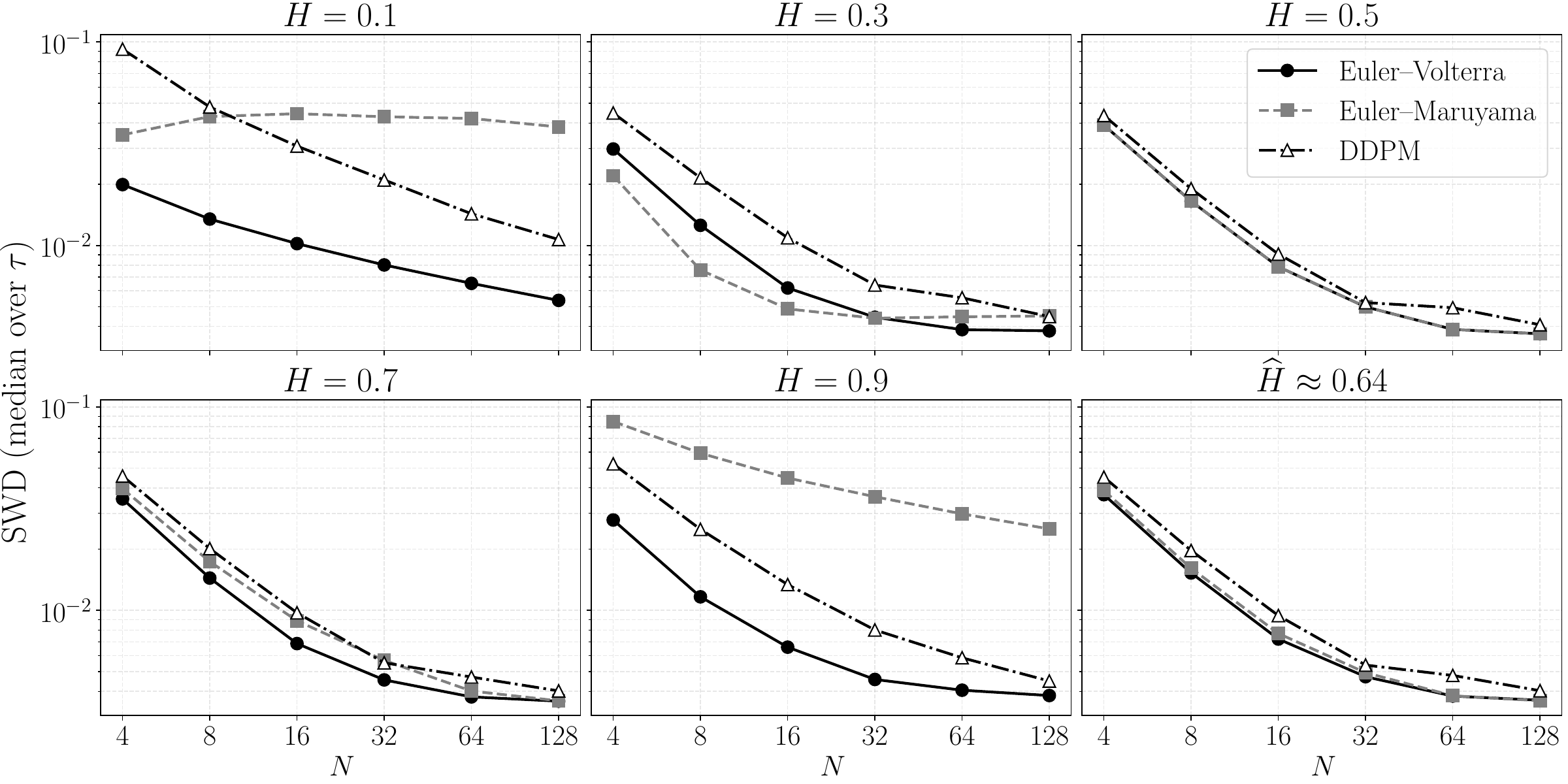}
    \caption{Integration errors measured by taking the median over the SWD errors at marginals times of $Y$. 
    We see that the Euler--Volterra integrator is especially better than others when $H$ is far away from the Brownian motion setting $H=0.5$. }
    \label{fig:integrator-compare}
\end{figure}

The integrator errors measured marginally overtime are shown in Figure~\ref{fig:integrator-compare}. 
We see from the figure that the Euler--Volterra integrator outperforms the Euler--Maruyama and DDPM integrators when $H$ deviates from the standard Brownian motion setting $H=0.5$. 
When $H$ is near $0.5$, there is no significant difference among the integrators, since the driving path is close to a standard Brownian motion. 
However, when $H$ differs from $0.5$, exact integration with respect to the kernel $K$ becomes necessary for accurate simulation. 
For instance, at the rough regime $H=0.1$, Euler--Volterra significantly improves, whereas the Euler--Maruyama (with midpoint rule to avoid singularity) appears to diverge. 

Figure~\ref{fig:integrator-compare-joint-path} shows the integrator error in terms of joint path distribution. 
We compute the exact first two moments of the path of $Y_{[0, T]}$ and then compare them to that of the sample paths using Bures distance. 
In the figure we see that Euler--Volterra integrator remains the best in all cases, but the gain over other integrators becomes smaller than that of the marginal errors previously. 
This makes sense because the Euler--Volterra level 1 integrator has an error bottleneck induced by the cross-covariance approximation which significantly affects the path-level quality.

The tests here have focused on comparison of integrators numerically for a given Volterra-driven SDE without a notion of generative sampling. 
In the next section, we analyse the errors in terms of generative sample quality.

\subsection{Generative sampling comparison}
\label{sec:exp-checkerboard-samples}
In Section~\ref{sec:main} we have explained that a Volterra diffusion model is marginally equivalent to a standard diffusion model in continuous time. 
Therefore, in this section we analyse how a Volterra diffusion model differs from a standard diffusion model under discrete-time approximations. 
Based on the noise scheduler perspective, we especially distinguish two scenarios. 
The first, is to compare two standard diffusion models 
\begin{equation*}
    \diff \mathring{X}_t = g_{t} \diff \mathring{W}_t \quad \text{against}\quad\diff \mathring{X}_t = K(T, T-t) \diff \mathring{W}_t
\end{equation*}
where they are driven by the same standard Brownian motion but with different noise schedulers. 
Here, $g$ stands for any commonly used scheduler, such as linear, cosine, and geometric, and $K(T, T-\cdot)$ stands for the Volterra kernel/scheduler. 
In this setting, we aim to find out whether the implied noise scheduler from a Volterra diffusion model is a useful scheduler for generative sampling. 
The another scenario focuses on comparing
\begin{equation*}
    \diff \mathring{X}_t = g_{t} \diff \mathring{W}_t \quad \text{against}\quad\diff X_t = g_t \diff B_t
\end{equation*}
where the former is a standard diffusion model and the latter is that by replacing the driven term with a Volterra process $B$, both under the same noise scheduler $g$. 
This isolates the noise scheduler perspective and tests if a Volterra process can be a better replacement to standard Brownian motion when constructing a diffusion model for generative sampling. 
Alternatively, this can also be viewed as comparing $g$ and the associated $\varphi$ at the first scenario.

In both the two scenarios above, we measure the performance with SWD and TV metrics which account for distributional and structural errors, respectively. 
Technical details are in Appendix~\ref{app:checkerboard}. 
The results and analysis are as follows.

\begin{figure}[t!]
    \centering
    \includegraphics[width=.99\linewidth]{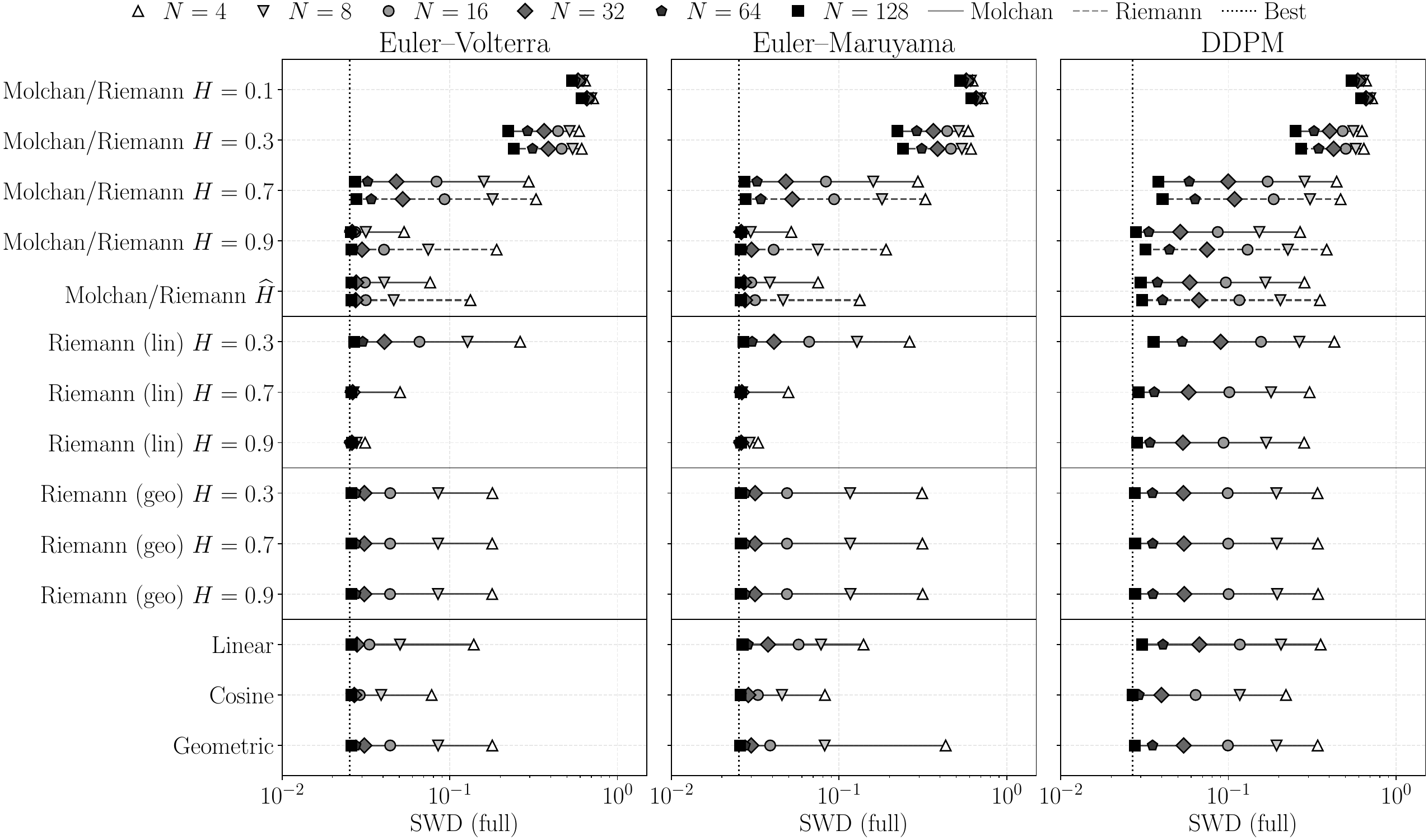}
    \caption{Sliced Wasserstein distances (SWDs) under different settings. 
    Lines with labels ``Riemann (lin/geo)'' stand for diffusion models using the linear/geometric scheduler and Riemann--Liouville noising. 
    Other lines represent standard diffusion models under their labelled schedulers. }
    \label{fig:checkerboard-swd-full}
\end{figure}
 
\begin{figure}[t!]
    \centering
    \includegraphics[width=.99\linewidth]{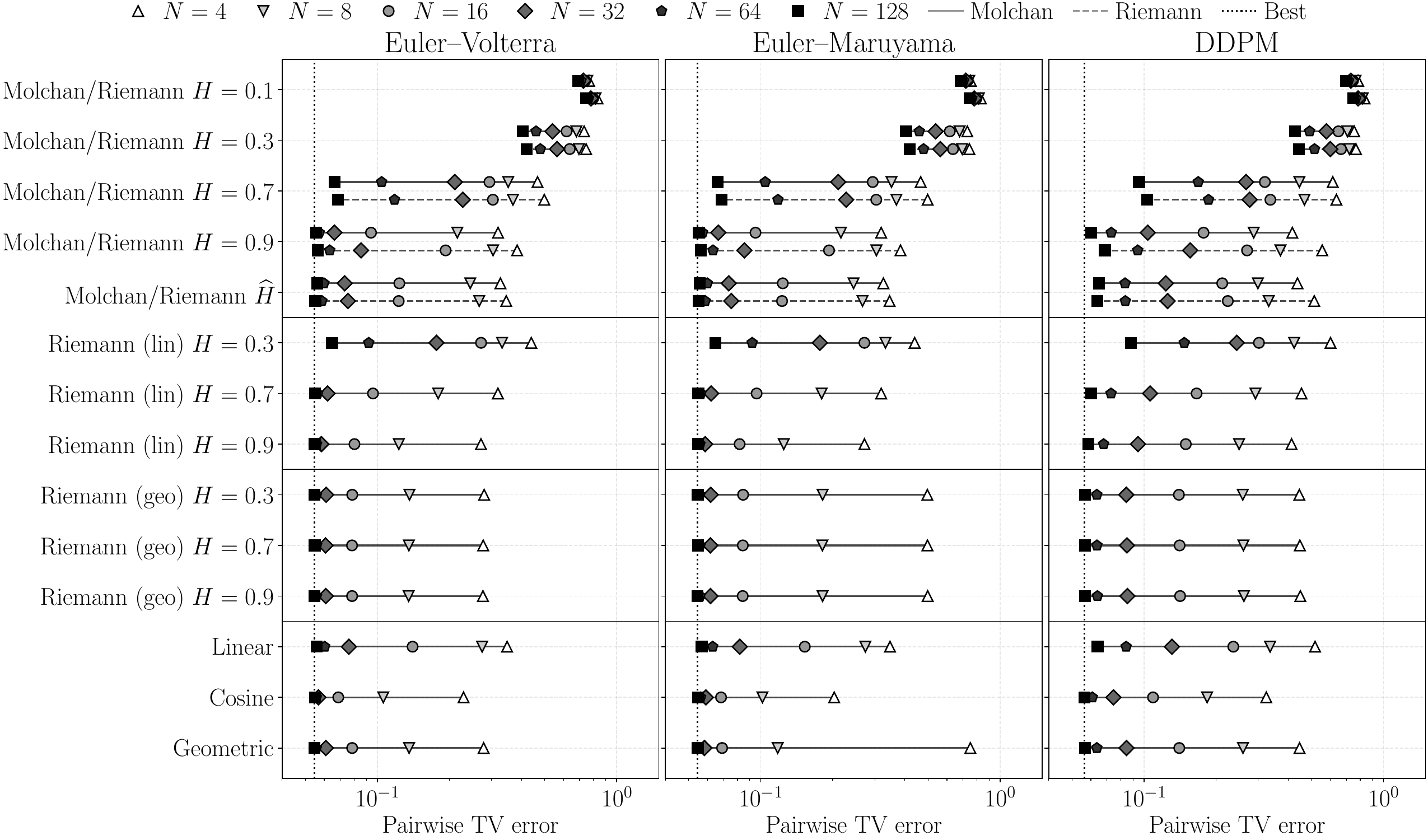}
    \caption{Total variation (TV) under different settings. 
        Lines with labels ``Riemann (lin/geo)'' stand for diffusion models using the linear/geometric scheduler and Riemann--Liouville noising. 
        Other lines represent standard diffusion models under their labelled schedulers.}
    \label{fig:checkerboard-tv}
\end{figure}

The first clear empirical conclusion is that we find no cases when using the rough setting $(H < 0.5)$ of fBM kernel as a noise scheduler is useful for generative sampling.
In Figures~\ref{fig:checkerboard-swd-full} and~\ref{fig:checkerboard-tv}, both the Molchan--Golosov and Riemann--Liouville noise schedulers give clearly the worst results at $H=0.1$ and 0.3. 
The reason can be intuitively explained in Figure~\ref{fig:scheduler-vis}, where the scheduler in rough regime denoises too less at early generative time and too much at late time. 
This is opposite to the common design principle~\citep{Karras2022} where one typically lets the scheduler be flat at the late generative time. 
Moreover, at the rough regime $v_\tau$ becomes significantly stiff as $\tau\to1$ which gives numerical difficulties for integrators. 

The another finding is that even at the smooth regime $H>0.5$, the fBM noise scheduler is either in line or worse than the commonly used scheduler, notably the geometric scheduler. 
In Figure~\ref{fig:checkerboard-tv} we find that the TV errors of fBM schedulers are worse than the geometric scheduler basically for all integrators and all $N$. 
This is also reflected by the visual inspection in Figure~\ref{fig:checkerboard-demo}, where we see that the approximate checkerboard distribution by Molchan--Golosov $H=0.9$ does not well preserve the sharp grid structure. 
Although the differences among schedulers disappears as $N\to\infty$, a noise scheduler is deemed useful when it works for small $N$ setting, and this appears not to be the case for fBM schedulers. 
On the other hand, the SWD errors in Figure~\ref{fig:checkerboard-swd-full} give a complementary view. 
The Molchan/Riemann scheduler at $H=0.9$ gives less SWD errors than that of geometric for $N \leq 16$.
This indicates that the fBM scheduler may still be useful for preserving the checkerboard target at an overall distributional and statistical level (e.g., mean and covariance). 

On the other hand, in the second scenario when replacing a standard Brownian motion with a Volterra process under the same scheduler, the Volterra setting can be useful. 
More precisely, it is useful in the sense that replacing $\mathring{W}$ by $B$ with a suitable $H$ generally does not deteriorate the errors. 
In Figures~\ref{fig:checkerboard-swd-full} and~\ref{fig:checkerboard-tv} we see that Riemann (lin) $H\geq 0.7$ significantly improves over the standard diffusion model with linear scheduler in terms of both SWD and TV errors for every $N$ and every integrator. 
This is also reflected by the samples in Figure~\ref{fig:checkerboard-demo}, and it is also consistent with the empirical findings in~\citet{Nobis2024}.
Surprisingly, Riemann (lin) $H=0.9$ has a noticeable small SWD error which is the least across all lines in Figure~\ref{fig:checkerboard-swd-full}, although the significance becomes less under the TV error. 
However, under the geometric scheduler, replacing by an Riemann fBM kernel gives almost the same results as a standard diffusion model but still not worse neither, under the Euler--Volterra integrator. 
Similar to the first scenario, the rough regime is not found to be useful here neither. 

Apart from the main findings above, the results also show a few minor insights. 
First, the difference between using a Molchan--Golosov or Riemann--Liouville kernel is insignificant. 
Only in the cases $H\approx0.9$, the Molchan--Golosov kernel shows significant improvements over Riemann--Liouville. 
Secondly, the estimated $\widehat{H}$ by using Gaussian approximation to $\pi$ works to some extent, and $\widehat{H}$ often outperforms $H=0.9$ for Riemann--Liouville kernel but underperforms for Molchan--Golosov kernel. 
Finally, the Euler--Volterra integrator is generally better than the other considered integrators, especially for small $N$. 

As a summary for this checkerboard experiment, we do not see a significant advantage of using fBM kernels as noise schedulers for generative sampling.
This is heuristically sensible, as fBM kernels were not invented for the purpose of generative sampling at the first place albeit the interesting connections. 
It is unlikely that fBM schedulers outperforms common schedulers which have been specifically engineered for generative sampling.
On the other hand, we find that replacing a standard Brownian motion by an fBM at the smooth regime is a more useful consideration than using fBM solely as a noise scheduler, however, the improvement is often marginal for already-working-well schedulers. 

\section{Conclusions}
\label{sec:conclusions}
In this paper, we have developed a new time reversal theory for generative diffusion models driven by Volterra processes which allows for encoding path memory into the design of diffusion models. 
The main finding is that due to the Gaussianity and kernel representation of Volterra processes, we can obtain the exact time reversal in closed form, which is in contrast to prior work that introduce Markovian approximations. 
Based on this finding, we have further shown that any Volterra diffusion model can be exactly obtained in continuos-time by a time and state transformation (i.e., EDM) of a standard diffusion model, and by a deterministic memory integration upon the transformed.
The Volterra kernel implies a noise scheduler for a standard diffusion model, and this standard setting is all it needs to generate samples from a Volterra diffusion model. 
Following this continuous-time equivalence, we then have developed numerical schemes for discrete-time approximations and we have analysed the conditions when a Volterra setting is guaranteed to be better than standard ones. 
Finally, we have developed the conditional versions of the time reversal also in closed form, enabling posterior sampling of Volterra diffusion models. 
Importantly, we have developed the Feynman--Kac tilting over the Volterra path which is a notable case where the Volterra path is explicitly exploited unlike for unconditional sampling problems. 


\acks{Computational resources were provided by the National Academic Infrastructure for Supercomputing in Sweden (NAISS), funded by the Swedish Research Council.
The authors would like to thank Gabriel Nobis for discussions.}


\newpage

\appendix
\section{Volterra reversal properties}
We throughout use the following assumption on the data distribution.

\begin{assumption}
    \label{assp:data}
    The data distribution $\pi$ has finite second moment $\int x^2 \diff \pi(x) < \infty$, weakly differentiable density, and square-integrable score $\int \norm{\grad\log\pi(x)}_2^2 \diff \pi(x) < \infty$. 
\end{assumption}

Thanks to the assumption above, we have $\grad\log\rho_\tau(Z_\tau) = \expecbig{\grad\log\pi(X_0) \cond Z_\tau}$ for all $\tau\in[0,T]$.
Then by Jensen, we have $\expecbig{\norm{\grad\log\rho_\tau(Z_\tau)}_2^2} \leq \expecbig{\norm{\grad\log\pi(X_0)}_2^2} < \infty$.
The assumption is common for generative diffusion models, where the weak differentiation part is mainly used to ensure a uniform bound of the score:
There is a well known bound that $\expec{\norm{\grad\log\rho_\tau(Z_\tau)}_2} \leq \sqrt{d \, v_\tau^{-1}} < \infty$, but it holds only up to $\tau < T$. 
In principle, Theorem~\ref{thm:rev} does not need the weak differentiability per se, but without it, the assumption on data will transfer to an assumption of the integratability of the Volterra kernel which is more implicit. 

\begin{lemma}[Integratability]
    \label{lemma:app-integratability}
    For every $p+q \leq 2$, $p, q\geq 0$, and $0 \leq \tau \leq T$, we have
    \begin{equation}
        \int^\tau_0 K_H(\tau, u)^p \, K_H(T, u)^q \diff u \leq T^{q\, H} \, \tau^{p \, H + 1 - \frac{p +q}{2}}. 
    \end{equation}
    Moreover, for $r=1$, 
    \begin{equation}
        \expecbigg{\int^\tau_0\norm{\grad\log\rho_u(Z_u)}_2^r \, K_H(\tau, u)^p \, K_H(T, u)^q \diff u} < \infty. 
        \label{equ:app-score-integratibility}
    \end{equation}
\end{lemma}

\begin{proof}
    By H\"{o}lder inequality, 
    \begin{equation*}
        \begin{split}
            \int^\tau_0 K_H(\tau, u)^p \, K_H(T, u)^q \, 1^{2-(p+q)} \diff u &\leq \biggl(\int^\tau_0 K_H(\tau, u)^2 \diff u\biggr)^{\frac{p}{2}} \biggl(\int^\tau_0 K_H(T, u)^2 \diff u\biggr)^{\frac{q}{2}} \, t^{1-\frac{p+q}{2}}\\
            &\leq t^{p \, H} \, T^{q\,H} \, t^{1-\frac{p+q}{2}},
        \end{split}
    \end{equation*}
    where the last line is obtained by It\^{o} isometry $\int^\tau_0 K(T, u)^2 \diff u \leq \int^T_0 K(T, u)^2 \diff u = \expec{B_T^2} = T^{2\,H}$.
    Consequently, the result generalises to any Gaussian process $B_t = \int^t_0 K(t, s) \diff \overline{W}_s$ with finite variance $\expec{B_t^2} < \infty$. 
    For the score part, the finiteness comes from Assumption~\ref{assp:data}. 
    Hence, the integratibility of Equation~\eqref{equ:app-score-integratibility} is also true. 
\end{proof}

\begin{lemma}
    \label{lemma:app-markov-z}
    The process $Z$ in Theorem~\ref{thm:rev} is Markov in $\calG$. 
\end{lemma}

\begin{proof}
    Recall that $\calG_s = \sigma(Z_s) \vee \calF_s$, and that $Z_\tau$ and $Z_s$ together are independent of $\calF_s$ for $s\leq\tau$. 
    Therefore for any bounded test function $\phi$ we have $\expec{\phi(Z_\tau) \cond \calG_s} = \expec{\phi(Z_\tau) \cond Z_s}$
\end{proof}


\section{Proof of Proposition~\ref{prop:ou-reversal}}
\label{app:ou}
This section proves the time reversal of $\widetilde{X}_t = X_0 + \int^t_0 \alpha_s \, \widetilde{X}_s \diff s + \int_0^t \beta_s \diff B_s$, where $B$ the Volterra process. 
\begin{proof}
    Recall the solution
    \begin{equation}
        \widetilde{X}_t = \Phi_t \, X_0 + \Phi_t \, H_t, \quad \Phi_t \coloneqq \exp\biggl(\int^t_0 \alpha_s \diff s \biggr), \quad H_t \coloneqq \int^t_0 \Phi_s^{-1} \, \beta_s \diff B_s, 
    \end{equation}
    with semigroup $\Phi$. 
    This is the forward noising in Equation~\eqref{equ:fwd}, but here driven by $H_t$ instead of $B_t$, and with a state scaling. 
    So, similarly, define the reverse increment process 
    \begin{equation}
        \overline{H}_\tau \coloneqq H_T - H_{T -\tau},
    \end{equation}
    and correspondingly $\widetilde{Y}_\tau \coloneqq \widetilde{X}_{T-\tau} = \Phi_{T- \tau} \, X^-_{T-\tau} \coloneqq \Phi_{T-\tau} \, Y^-_\tau$, with $X^-_t \coloneqq X_0 + H_t$ as the state-scaled noising process. 
    Then we get
    \begin{equation}
        Y^-_\tau = Y^-_0 - \overline{H}_\tau.
    \end{equation}
    To re-apply the procedure in Theorem~\ref{thm:rev}, the key is to show an integral form of $\overline{H}_\tau$ driven by a standard Brownian motion. 
    The detailed derivation is in the following equation. 
    \begin{equation*}
        \begin{split}
            \overline{H}_\tau = \int^T_{T-\tau} \Phi_s^{-1} \, \beta_s \diff B_s &\overset{s=T-u}{=} \int^0_\tau \Phi_{T-u}^{-1} \, \beta_{T-u} \diff B_{T-u} \\
            &= \int^\tau_0 \Phi_{T-u}^{-1} \, \beta_{T-u} \diff (B_T - B_{T-u} - B_T) \\
            &= \int^\tau_0 \Phi_{T-u}^{-1} \, \beta_{T-u} \diff \overline{B}_u \\
            &= \int^\tau_0 \Phi_{T-u}^{-1} \, \beta_{T-u} \diff \int^u_0 K(u, s) \diff \overline{W}_s \\
            &= \int^\tau_0 \Theta(\tau)\,K(\tau, s) \diff \overline{W}_s - \int^\tau_0 \Theta'(u) \int^u_0 K(u, s) \diff \overline{W}_s \diff u \\
            &= \int^\tau_0 \Theta(\tau)\,K(\tau, s) \diff \overline{W}_s - \int^\tau_0 \Theta'(u) \int^\tau_0 K(u, s) \,\indicator_{[0, u]}(s) \diff \overline{W}_s \diff u \\
            &= \int^\tau_0 \Theta(\tau)\,K(\tau, s) \diff \overline{W}_s - \int^\tau_0 \int^\tau_0 \Theta'(u)  K(u, s) \,\indicator_{[0, u]}(s) \diff u\diff \overline{W}_s \\
            &= \int^\tau_0 \Theta(\tau)\,K(\tau, s) \diff \overline{W}_s - \int^\tau_0 \int^\tau_s \Theta'(u)  K(u, s) \diff u\diff \overline{W}_s \\
            &= \int^\tau_0 \varphi(\tau, s) \diff \overline{W}_s
            \label{equ:H-bar}
        \end{split}
    \end{equation*}
    where $\Theta(\tau) \coloneqq \Phi_{T-\tau}^{-1}\,\beta_{T-\tau}$, $\varphi(\tau, s) \coloneqq \Theta(\tau)\,K(\tau, s) - \int^\tau_s \Theta'(u) \, K(u, s) \diff u$. 
    In the derivation above, we applied integration-by-part on $\int^\tau_0 \Phi_{T-u}^{-1} \, \beta_{T-u} \diff \int^u_0 K(u, s) \diff \overline{W}_s$ and Fubini. 
    These technical steps are well justified due to Lemma~\ref{lemma:app-integratability}. 
    It is also possible to apply integration-by-parts on the kernel $K$ which does not require differentiating $\Theta$. 
    
    With $\overline{H}_\tau = \int^\tau_0 \varphi(\tau, s) \diff \overline{W}_s$ as the driving noise for $Y^-_\tau$, we re-apply the procedure of Theorem~\ref{thm:rev} by replacing $\overline{B}$ with $\overline{H}$ to obtain the reversal of $Y^-$, and then scale back to $\widetilde{Y}$ with $\widetilde{Y}_\tau = \Phi_{T - \tau} \, Y^-_\tau$. 
    This concludes the final result. 
\end{proof}

\section{Volterra calculus and numerics}
\label{app:volterra-cal}
Fractional Brownian motion is an important class of Volterra Gaussian processes. 
In this section we list a few important properties that we use throughout the paper.

\subsection{Molchan--Golosov properties}
\label{app:molchan-properties}
In this paper we frequently use some common properties of the Molchan--Golosov fBM in Definition~\ref{def:fbm}. 
The first and obvious one is that 
\begin{equation}
    \varr{B_T} = T^{2 \, H}
\end{equation}
by It\^{o} isometry. 
Also applying the isometry, we have an upper bound for the predictive variance
\begin{equation}
    \begin{split}
        v_\tau \coloneqq \int_\tau^T K_H(T, u)^2 \diff u &\leq \int_\tau^T K_H(T, u)^2 \diff u + \int^\tau_0 (K_H(T, u) - K_H(\tau, u))^2 \diff u \\
        &= \varr{B_T - B_\tau}  = (T-\tau)^{2\, H}.
        \label{equ:app-v-bound}
    \end{split}
\end{equation}
The lower bound of $v_\tau$ is hard to identified explicitly, but \citet[][Eq. 2.2]{Galeati2024} show that there exists a constant $\delta_H>0$ such that $v_\tau \geq \delta_H \,\abs{T-\tau}^{2 \, H}$. 
Also due to the upper bound, the constant $\delta_H \leq 1$ cannot be larger than one. 
Moreover, \citet[][Prop. 3.3]{Sottinen2017} show the asymptotics that $v_\tau = \frac{c_H}{2\,H} \, (T-\tau)^{2\,H} + o((T-\tau)^{2\,H})$, hence, the constant $\delta_H \leq c_H \, / \, (2\,H)$ must be smaller than that leading factor. 
Finally, combined with the kernel lower bound in~\citet[][Eq. 2.15]{Hao2026} and~\citet[][Lemma 5.3]{Jaramillo2023} we have
\begin{equation}
    v_\tau \geq \frac{c_H}{2\,H}\,(T-\tau)^{2\,H}.
\end{equation}

\subsection{Closed-form formula of Molchan--Golosov predictive variance}
\label{app:molchan-variance-formula}
Computing the predictive variance $v$ is the key in using Molchan--Golosov fBM in practice, since a substantial portion of quantities in this paper relies on computing $v$. 
The naive way is to approximate $v_\tau \coloneqq \int_\tau^T K_H(T, u)^2 \diff u$ with quadrature, but this applies efficiently only when the time interval $T-\tau$ is not large. 
Instead, we show that the predictive variance can be computed in closed form (in the sense of transcendental functions that can be numerically computed up to machine precision). 

Recall the kernel $K_H$ in Equation~\eqref{equ:molchan-golosov}. 
By investigating at its integral part, it can be represented by the regularised incomplete beta function for computation favour~\citep[][Thm. 4.1]{Nuzman2000}:
\begin{equation}
    \begin{split}
        K_H(t, s) = 
        \begin{cases}
            c_H^{1/2}\,\bigl(\frac{t \, (t-s)}{s}\bigr)^{H-\frac{1}{2}} + \frac{H}{c_H^{1/2}}\, s^{H-\frac{1}{2}} \, I_{1-s/t}(H+\frac{1}{2}, 1 - 2\,H), &H<\frac{1}{2}, \\
            \frac{c_H^{1/2}}{2}\,\bigl(\frac{t \, (t-s)}{s}\bigr)^{H-\frac{1}{2}} + \frac{H}{c_H^{1/2}}\, s^{H-\frac{1}{2}} \, I_{1-s/t}(H-\frac{1}{2}, 2 - 2\,H), &H>\frac{1}{2},
        \end{cases}
    \end{split}
\end{equation}
where $I_x$ is the incomplete regularised beta function with $x=1-s\,/\,t$.
Then we have the following result. 

\begin{proposition}
    \label{prop:exact-variance}
    For all $H\in(0, 1)$, $H\neq 1\,/\,2$, and $0\leq t \leq T$, we have 
    \begin{equation}
        \int^t_0 K_H(T, s)^2 \diff s = T^{2\, H} \,\bigl( \zeta^2\,\calI_1 + 2\,\zeta\,\eta \,\calI_2 + \eta^2 \, \calI_3 \bigr),
    \end{equation}
    where 
    \begin{equation}
        \begin{split}
            \zeta &\coloneqq
            \begin{cases}
                c_H^{1/2}, & H<1/2, \\
                \frac{1}{2}\,c_H^{1/2}, & H > 1/2
            \end{cases}, \quad \eta \coloneqq H \, c_H^{-1/2}, \quad \chi \coloneqq 1-t/T, \\
            a &\coloneqq 
            \begin{cases}
                H+1/2, & H < 1/2, \\
                H-1/2, & H > 1/2,
            \end{cases}\quad
            b \coloneqq 
            \begin{cases}
                1-2\,H, & H < 1/2, \\
                2-2\,H, & H > 1/2,
            \end{cases} \\
            \calI_1 &= B(2\,H, 2 - 2\,H)\,\bigl(1 - I_{\chi}(2\,H, 2-2\,H)\bigr), \\
            \calI_2 &= \frac{1-\chi^{H+1/2}\,I_\chi(a, b)}{H+1/2} - \frac{B(H+\frac{1}{2}+a, b) \, \bigl(1 - I_\chi(H + \frac{1}{2}+a, b)\bigr)}{(H+1/2)\,B(a, b)}, \\
            \calI_3 &= \frac{(1-\chi)^{2\,H}\,I_\chi(a, b)^2}{2\,H} + \calI_4, \\
            \calI_4 &= 
            \begin{cases}
                (H \, B(a, b))^{-1} \, \calI_2, & H<1/2, \\
                (H \, B(a, b))^{-1} \,(\calI_5 - \calI_2), & H>1/2,
            \end{cases} \\
            \calI_5 &= \frac{1 - \chi^{H-\frac{1}{2}}\,I_\chi(a, b)}{H-1/2} - \frac{B(2\,H-1, 2-2\,H)\,\bigl(1 - I_\chi(2\,H-1, 2-2\,H)\bigr)}{(H-\frac{1}{2})\,B(a, b)}
        \end{split}
    \end{equation}
\end{proposition}
\begin{proof}
    Define change of variable $s=T \, (1-u)$ so that $\diff s = -T \diff u$. 
    Taking the square and the change-of-variable in the integral, then 
    \begin{equation}
        \int^t_0 K_H(T, s)^2 \diff s = T^{2\, H} \,\bigl( \zeta^2\,\calI_1 + 2\,\zeta\,\eta \,\calI_2 + \eta^2 \, \calI_3 \bigr)
    \end{equation}
    with 
    \begin{equation}
        \begin{split}
            \calI_1 &\coloneqq \int_{\chi}^1 u^{2\,H-1} \, (1-u)^{1-2\,H}\diff u, \\
            \calI_2 &\coloneqq \int_{\chi}^1 u^{H-1/2} \, I_u(a, b) \diff u, \\
            \calI_3 &\coloneqq \int_{\chi}^1 (1-u)^{2\,H-1}\,I_u(a,b)^2 \diff u.
        \end{split}
    \end{equation}
    The next is to represent the three integrals above in close form in terms of beta functions. 
    By~\citet[][Ch. 8.17]{Olver2010handbook}, we use the two recurrence properties
    \begin{equation}
        \partial_x I_x(y, z) = \frac{x^{y-1} \,(1-x)^{z-1}}{B(y, z)}, \quad \int_x^1 u^{y-1}\,(1-u)^{z-1} \diff u = B(y, z)\,\bigl( 1 - I_x(y, z) \bigr).
    \end{equation}
    Hence, immediately, 
    \begin{equation*}
        \calI_1 = B(2\,H, 2 - 2\,H)\,\bigl(1 - I_{\chi}(2\,H, 2-2\,H)\bigr). 
    \end{equation*}
    For $\calI_2$ apply integration by parts
    \begin{equation*}
        \begin{split}
            \calI_2 &= \int_{\chi}^1 I_u(a, b) \diff \frac{u^{H+\frac{1}{2}}}{H+\frac{1}{2}} \\
            &= (H+1/2)^{-1}\,\Bigl(1-I_{\chi}(a, b)\,\chi^{H+\frac{1}{2}}\Bigr) - \int_{\chi}^1 \frac{u^{H+\frac{1}{2}+a-1}\,(1-u)^{b-1}}{(H+1/2) \,B(a, b)}\diff u \\
            &= (H+1/2)^{-1} \, \Bigl[1-I_{\chi}(a, b)\,\chi^{H+\frac{1}{2}} - \frac{B(H+\frac{1}{2}+a, b)(1-I_\chi(H+\frac{1}{2}+a, b))}{B(a, b)}\Bigr].
        \end{split}
    \end{equation*}
    For $\calI_3$, apply similarly the integration by parts we obtain
    \begin{equation}
        \begin{split}
            \calI_3 &= \int_\chi^1 I_u(a, b)^2 \diff \Bigl[-\frac{(1-u)^{2\,H}}{2\,H}\Bigr] \\
            &= I_\chi(a, b)^2\frac{(1-\chi)^{2\,H}}{2\,H} + \int_\chi^1 \frac{u^{a-1} \, (1-u)^{2\,H+b-1}}{H\,B(a,b)}\,I_u(a, b) \diff u
        \end{split}
    \end{equation}
    Note that the two exponents above $a-1 = H-1/2$ and $2\,H+b-1=0$ when $H<1/2$, and respectively $H-3/2$ and $1$ when $H>1/2$. 
    Applying again the same integration by parts a few more times as for $\calI_2$ arrive at the final results. 
\end{proof}

\subsection{OU scheduler derivation under Riemann--Liouville}
\label{app:riemann-lin-geo-scheduler}
In Section~\ref{sec:ou} we have established the result of the Volterra diffusion with general OU scheduler $(\alpha, \beta)$. 
In this section we derive explicit formulae for $\varphi$ with $\sqrt{\beta}$ being some commonly used noise schedulers. 
Here we focus on Riemann--Liouville kernel $K(t, s) = (t - s)^{H - 1\,/\,2} \, /\,\Gamma(H + 1\,/\,2)$ which gives simple and closed-form $\varphi$ using integration-by-parts. 
The results become non-trivial for Molchan--Golosolv kernels.

Suppose that $\alpha \equiv 0$, $\beta_t = q \, \sqrt{(a + b \, t)}$ which amounts to a linear noise scheduler.
Then
\begin{equation*}
    \begin{split}
        \varphi(\tau, s) &\coloneqq \Theta(\tau)\,K(\tau, s) - \int^\tau_s K(u, s) \diff \Theta(u) \\
        &= \beta_{T-\tau} \, K(\tau,s) + \frac{q^2\,b}{2\,\Gamma(H+\frac{1}{2})} \,\int^\tau_s \frac{(u-s)^{H-\frac{1}{2}}}{\beta_{T-u}}\diff u \\
        &= \frac{\beta_{T-\tau} \, (\tau-s)^{H-\frac{1}{2}}}{\Gamma(H+\frac{1}{2})} + \frac{\Gamma(\frac{1}{2})\, (q^2 \, b)^{\frac{1}{2}-H}}{2\,\Gamma(H+1)}\,\beta_{T-s}^{2\,H} \, I_{q^2\,b\,(\tau-s) \,/\,\beta_{T-s}^2}\Bigl(H+\frac{1}{2}, \frac{1}{2}\Bigr),
    \end{split} 
\end{equation*}
where recall that $I$ stands for the regularised incomplete beta function. 
The corresponding variance $\int^\tau_0 \varphi(T, s)^2\diff s$ needs to be approximated numerically. 

For the geometric scheduler, suppose that $\alpha \equiv 0$, $\beta_t = q\, \expp^{\lambda \, t}$. 
Then
\begin{equation*}
    \begin{split}
        \varphi(\tau, s) &= \beta_{T-\tau} \, K(\tau,s) + \frac{\lambda}{\Gamma(H+\frac{1}{2})}\,\int^\tau_s (u-s)^{H-\frac{1}{2}}\,\beta_{T-u} \diff u \\
        &= \frac{\lambda^{\frac{1}{2}-H} \, \beta_{T-\tau}}{\Gamma(H+\frac{1}{2})}\Bigl( (\lambda \, (\tau-s))^{H-\frac{1}{2}} + \expp^{\lambda \, (\tau-s)} \,\overline{\Gamma}(H+1\,/\,2, \lambda \, (\tau-s))\Bigr)
    \end{split} 
\end{equation*}
where $\overline{\Gamma}$ stands for the lower incomplete gamma function. 
The variance $ \int^\tau_0 \varphi(T, s)^2 \diff s$ corresponding to the geometric scheduler can be derived in closed form in terms of generalised hypergeometric function. 

\subsection{Euler--Volterra level 2}
\label{app:euler-volterra-lv2}
The Euler--Volterra method developed in Section~\ref{sec:integrators} leverages the exact computation of the predictive variance $V$ in Equation~\eqref{equ:arbitrary-pred-variance}. 
As a consequence, the simulation for the path of $Z$ is almost exact except for the score freezing error. 
However, the Volterra path of $Y$ has an additional error due to the Cauchy approximation introduced in order to use $V$. 
The level 2 construction aims to eliminate this error by leveraging the predictive covariance
\begin{equation}
    C_{i,k,j} \coloneqq \int_{\tau_{j-1}}^{\tau_j}K(\tau_i, s) \, K(\tau_k, s)  \diff s, \quad j \leq i, \quad j \leq k.
\end{equation}
with an important relation to the variance:
\begin{equation}
    C_{i,k,j} = V_{i, j} = \int_{\tau_{j-1}}^{\tau_j} K(\tau_i, s)^2 \diff s, \quad i=k.
\end{equation}
Immediately, we can approximate the drift part
\begin{equation}
    \int^{\tau_j}_{\tau_{j-1}} K(\tau_i, u) \, K(T, u) \, \grad\log\rho_u(Z_u) \diff u \approx C_{i,N, j}\,\grad\log\rho_{\tau_{j-1}}(Z_{\tau_{j-1}}). 
\end{equation}
The non-trivial part is using $C$ to jointly simulate the driving noises of $Z$ and $Y$ which are coupled by the same Brownian motion.
There are two take-on of the problem. 
First, write their driving noises in Theorem~\ref{thm:rev} at the time partition by
\begin{equation*}
    \begin{split}
        \calY_{\tau_i} &= \int_0^{\tau_i} K(\tau_i, s)\diff W_s= \sum_{j=1}^i \int^{\tau_j}_{\tau_{j-1}} K(\tau_i, s)\diff W_s \eqqcolon \sum_{j=1}^i A_{i, j}, \\
        \calZ_{\tau_i} &= \sum_{j=1}^i K(T, s) \diff W_s \eqqcolon \sum_{j=1}^i F_j = \sum_{j=1}^i A_{N, j},
    \end{split}
\end{equation*}
where $A$ and $F$ are jointly Gaussian distributed. 
If we write
\begin{equation*}
    \begin{split}
        Y_{\tau_1} &= A_{1,1}, \\
        Y_{\tau_2} &= A_{2,1} + A_{2, 2}, \\
        Y_{\tau_3} &= A_{3,1} + A_{3, 2} + A_{3, 3}, \\
        &\vdots
    \end{split}
\end{equation*}
then it is clear that all the elements in a row are uncorrelated while all elements in a column are correlated.
As an example, $\lbrace A_{1,1}, A_{2, 1}, A_{3,1},\ldots \rbrace$ are correlated as they share the same Brownian increments. 
Moreover, their covariance is 
\begin{equation*}
    \cov{A_{i, j}, A_{k, j}} = C_{i, k, j}.
\end{equation*}
If $C$ is available, it is then possible to compute matrices
\begin{equation*}
    \Xi_j = 
    \begin{bmatrix}
        C_{j, j, j} & C_{j, j+1, j} & \cdots & C_{j, N, j} \\
        C_{j+1, j, j} & C_{j+1, j+1, j} & \cdots & C_{j+1, N, j} \\
        \vdots & &\ddots &\vdots \\
        C_{N, j, j} & C_{N, j+1, j} & \cdots & C_{N, N, j}
    \end{bmatrix},
    \quad j=1,2,\ldots, N,
\end{equation*}
and the algorithm for simulating the noise paths $\lbrace (\calY_{\tau_i}, \calZ_{\tau_i})\rbrace_{i=1}^N$ is as follows.
\begin{enumerate}
    \item Simulate i.i.d $\lbrace \epsilon_{i,j} \rbrace_{i,j=1}^N \sim \mathsf{N}(0, 1)$. 
    \item For $j=1,2,\ldots, N$, pre-compute $\Xi_1, \Xi_2, \ldots, \Xi_N$, and their Cholesky $L_1, L_2, \ldots, L_N$. 
    Compute vectors $A_{j:N, j} = L_j \, \epsilon_{j:N, j}$ and store them in a triangular matrix.
    \item Compute $Z_{\tau_i} = \sum_{j=1}^i A_{N, j}$ and $Y_{\tau_i} = \sum_{j=1}^i A_{i, j}$ for any $i = 1,2,\ldots, N$.
\end{enumerate}

However, this approach is algebraically expensive due to multiple Cholesky decompositions, although they remain at the pre-computation step and are far less expensive than neural network evaluations. 
A more computationally faster approach, is to directly draw a Gaussian process path jointly. 
Specifically, the aim is to draw a Gaussian vector
\begin{equation*}
    (F_1, F_2, \ldots, F_N, Y_{\tau_1}, Y_{\tau_2}, \ldots, Y_{\tau_{N-1}}),
\end{equation*}
where $Y_{\tau_N}$ is intentionally excluded as it is completely determined by $Y_{\tau_N} = Z_{\tau_N} = \sum_{j=1}^N F_j$ which will cause singularity. 
To sample the Gaussian vector above, its covariance matrix can be explicitly computed by
\begin{equation}
    \begin{split}
        \cov{F_i, F_j} &= 
        \begin{cases}
            C_{N, N, j} = V_{N, j}, & i=j, \\
            0, & i\neq j,
        \end{cases}\quad
        \cov{Y_{\tau_i}, F_j} = 
        \begin{cases}
            C_{i, N, j}, & j\leq i, \\
            0 & j > i,
        \end{cases}\\
        \cov{Y_{\tau_i}, Y_{\tau_k}} &= \sum_{j=1}^{\min(i, k)} C_{i,k,j}.
        \label{equ:euler-volterra-lv2-cov}
    \end{split}
\end{equation}
The resulting Euler--Volterra level 2 is shown in Algorithm~\ref{algo:euler-volterra-lv2}.

\begin{algorithm2e}[t!]
    \SetAlgoLined
    \DontPrintSemicolon
    \KwInputs{(Pre-trained) score $s$ as in Corollary~\ref{corrollary:reuse-ve}, and time grid $0 = \tau_0 < \tau_1 < \cdots < \tau_N = T$}
    \KwOutputs{The generative approximate sample path $Y_{0}, Y_{1}, \ldots, Y_{N}$}
    Pre-compute the covariance matrix $\Sigma$ of $(F_1, \ldots, F_N, \calY_{1}, \ldots, \calY_{N-1})$ in Equation~\eqref{equ:euler-volterra-lv2-cov}\;
    $Z_0 \gets Y_0 \sim \pi_{\mathrm{ref}} = \int \mathsf{N}(x_0, v_0) \diff \pi(x_0)$ \;
    $(F_1, \ldots, F_N, \calY_{1}, \ldots, \calY_{N-1}) \sim \mathsf{N}(0, \Sigma)$\;
    $\calY_N \gets \sum_{j=1}^N F_j$\;
    \For{$k=1, 2, \ldots, N$}{%
        $Z_{k} \gets Z_{k-1} + s(Z_{k-1}, v_{k-1}) \, C_{N, N, k} - F_k$\;
        $Y_{k} \gets Y_0 + \sum_{j=1}^k s(Z_{j-1}, v_{j-1}) \, C_{k, N, j} - \calY_k$
    }
    \caption{Euler--Volterra (level 2) for the fractional reversal in Theorem~\ref{thm:rev}}
    \label{algo:euler-volterra-lv2}
\end{algorithm2e}

However, the level 2 algorithm relies on the fact that the predictive covariance $C$ can be computed in closed form or at least it can be approximated to a good precision. 
In practice, $C$ can be approximated by quadrature methods if the Volterra kernel $K$ supports pointwise evaluation at open interval.
This may cause numerical problems due the positive definiteness of the covariance matrix approximation, but we leave it for future investigations. 

\subsection{Proof of Proposition~\ref{prop:scheduler-compare}}
\label{app:proof-scheduler-compare}
\begin{proof}
Write the marginal variance of the algorithm by $\widehat{\gamma}^\eta_k = \varr{\widehat{Z}_k^\eta}$. 
Then thanks to the linear Gaussian update of Equation~\eqref{label:num-analysis-z} we have
\begin{equation}
    \begin{split}
        \widehat{\gamma}^\eta_k &= \biggl(1 - \frac{v_{k-1}^\eta-v_k^\eta}{\gamma + v_{k-1}^\eta} \biggr)^2 \, \widehat{\gamma}_{k-1}^\eta + v^\eta_{k-1} - v_k^\eta, \quad \widehat{\gamma}_0^\eta \coloneqq \gamma_0^\eta = \gamma + v_0^\eta \\
        &= \biggl(\frac{\gamma + v_k^\eta}{\gamma + v^\eta_{k-1}}\biggr)^2 \, \widehat{\gamma}_{k-1}^\eta + v^\eta_{k-1} - v_k^\eta.
    \end{split}
\end{equation}
Unrolling this recursion gives the final marginal variance
\begin{equation}
    \widehat{\gamma}^\eta_N = (\gamma + v_N^\eta )^2\, \biggl(\frac{1}{\gamma + v_0^\eta} + \sum_{k=1}^N \frac{v_{k-1}^\eta - v_k^\eta}{(\gamma + v_{k}^\eta)^2}\biggr) = \gamma^2\, \biggl(\frac{1}{\gamma + v_0^\eta} + \sum_{k=1}^N \frac{v_{k-1}^\eta - v_k^\eta}{(\gamma + v_{k}^\eta)^2}\biggr),
    \label{equ:app-scheduler-compare-2}
\end{equation}
where $v^\eta_N = 0$. 
Now, to show that the error $\widehat{\gamma}_N^\eta - \gamma$ is positive:
\begin{equation}
    \begin{split}
        \widehat{\gamma}^\eta_N - \gamma &= \widehat{\gamma}^\eta_N - \gamma^2 \, \frac{1}{\gamma + v_N^\eta} = \widehat{\gamma}^\eta_N - \gamma^2\,\biggl(\frac{1}{\gamma+v^\eta_N} - \frac{1}{\gamma+v_0^\eta} + \frac{1}{\gamma+v_0^\eta}\biggr) \\
        &= \widehat{\gamma}^\eta_N - \gamma^2 \, \biggl(\frac{1}{\gamma+v_0^\eta} + \sum_{k=1}^N \frac{1}{\gamma+v^\eta_k} - \frac{1}{\gamma+v^\eta_{k-1}}\biggr) \\
        &= \widehat{\gamma}^\eta_N - \gamma^2 \, \biggl(\frac{1}{\gamma+v_0^\eta} + \sum_{k=1}^N \frac{v_{k-1}^\eta - v_k^\eta}{(\gamma+v_k^\eta) \, (\gamma+v^\eta_{k-1})}\biggr) \\
        &= \sum_{k=1}^N\frac{\gamma^2}{(\gamma+v^\eta_k)^2} \, \frac{(v^\eta_{k-1} - v^\eta_k)^2}{\gamma+v_{k-1}^\eta} >0.
        \label{equ:app-integrator-error}
    \end{split}
\end{equation}
This resembles the classical result that Euler integrator usually inflates target distribution's variance. 
Next we show that it is actually the last predictive variance $v_{N-1}^\eta$ and maximum slope of the scheduler $\eta$ that affects the most for the error $\widehat{\gamma}^\eta_N - \gamma$. 
To see the effect, take the last term of Equation~\eqref{equ:app-scheduler-compare-2} out and get
\begin{equation}
    \widehat{\gamma}^\eta_{N} = v_{N-1}^\eta+ \gamma^2\,\biggl(\frac{1}{\gamma + v_0^\eta} +\sum_{k=1}^{N-1} \frac{v_{k-1}^\eta - v_k^\eta}{(\gamma + v_{k}^\eta)^2} \biggr) > 0.
    \label{equ:app-scheduler-compare-n-1}
\end{equation}
Recall the two schedulers $g$ and $f$ which denoted by $v^g$ and $v^f$ for their predictive variances in place of $\eta$.
We can then use the supplied condition $v_{N-1}^f + \zeta_f \, \gamma \leq v_{N-1}^g$ to compare the two schedulers. 
By the definition of the maximum ratio $\zeta_f$ we have $\zeta_f \geq v_{k-1}^f\,/\,v_k^f\geq 1$, hence
\begin{equation}
    \gamma + v_{k-1}^f \leq \gamma +  \zeta_f \, v_k^f \leq \zeta_f \, (\gamma + v_k^f).
\end{equation}
Therefore,
\begin{equation}
    \begin{split}
        \sum_{k=1}^{N-1} \frac{v_{k-1}^\eta - v_k^\eta}{(\gamma + v_{k}^\eta)^2} \leq \sum_{k=1}^{N-1} \zeta_f\,\frac{v_{k-1}^\eta - v_k^\eta}{(\gamma + v_{k}^\eta) \, (\gamma + v_{k-1}^\eta)} &= \sum_{k=1}^{N-1} \zeta_f\,\biggl(\frac{1}{\gamma+v_k^\eta} - \frac{1}{\gamma+v_{k-1}^\eta}\biggr) \\
        &= \zeta_f \, \biggl(\frac{1}{\gamma + v_{N-1}^\eta} - \frac{1}{\gamma + v_0^\eta}\biggr). 
    \end{split}
\end{equation}
Substituting the inequality above back to Equation~\eqref{equ:app-scheduler-compare-n-1} gives $\widehat{\gamma}_N^f \leq v_{N-1}^f + \zeta_f \, \gamma$. 
This also shows a trivial error upper bound in Equation~\eqref{equ:integrator-error-bound}.
Then with the condition $v_{N-1}^f + \zeta_f \, \gamma \leq v_{N-1}^g$ concludes $\widehat{\gamma}_N^f\leq v_{N-1}^g < \widehat{\gamma}_N^g$.
As a side note, this has not used the assumption that the time grids are evenly placed, thus the results hold for flexible time partitions.

Next, we need show a more concrete case of $v$ where the condition $v_{N-1} + \zeta \, \gamma \leq v_{N-1}^g$ can be satisfied. 
Let $K$ be the Molchan--Golosov kernel, and assume a uniform time partition, that is, $\tau_k = \frac{k}{N}\,T$.
By Section~\ref{app:molchan-properties}, we have the bound 
\begin{equation}
    \frac{c_H}{2\,H} \, (T - \tau)^{2\,H} \leq v_\tau \leq (T - \tau)^{2\,H}, 
\end{equation}
thus
\begin{equation}
    \frac{v_{k-1}}{v_k} \leq \frac{(\frac{N-k+1}{N} \, T)^{2\, H}\,2\,H}{(\frac{N-k}{N}\,T)^{2\,H}\,c_H} = \frac{2\,H}{c_H} \, \biggl(1 + \frac{1}{N-k}\biggr)^{2\,H} \leq \frac{2^{2\,H+1}\,H}{c_H}, \quad v_{N-1} \leq \Bigl(\frac{T}{N}\Bigr)^{2\,H},
\end{equation}
thus $\zeta \leq 2^{2\,H+1}\,H\,/\,c_H$ for this specific case. 
For the scheduler $g$, we have 
\begin{equation}
    v^g_{N-1} = \int^T_{\tau_{N-1}} g_{T-u}^2 \diff u \overset{s=T-u}{=} \int^{T/N}_0 g_s^2\diff s \geq g_0^2 \, \frac{T}{N},
\end{equation}
since $t\mapsto g_t$ is positive and non-decreasing. 
Finally, to make the condition satisfied, set 
\begin{equation}
    v_{N-1} + \zeta \, \gamma \leq \Bigl(\frac{T}{N}\Bigr)^{2\,H} + \frac{2^{2\,H+1}\,H}{c_H}\,\gamma \leq g_0^2 \, \frac{T}{N} \leq v^g_{N-1}. 
\end{equation}
Note that the intermediate inequality above gives an explicit region that is easier to verify 
\begin{equation}
    \Bigl\lbrace (\Delta, H) \colon \Delta^{2\,H} - g_0^2 \, \Delta + \frac{2^{2\,H+1}\,H}{c_H}\,\gamma \leq 0 \Bigr\rbrace, \quad \Delta = T\,/\,N.
\end{equation}
But this stricter region will become empty when $g_0 = 0$ which is the case for many noise schedulers used in practice. 
\end{proof}

For multivariate Gaussian target the error can be similarly derived. 
We refers the readers to, for instance, \citet{Hurault2026, Benita2025} for inspiration.

\subsection{Details of admissible region visualisation}
\label{app:admissible-region-plot-details}
In Figure~\ref{fig:volterra-vs-other-schedulers}, we have compared to four commonly used noise schedulers in practice detailed as follows. 
\begin{itemize}
    \item Constant $g_t^2 = 1$ giving $v^g_\tau = \int^T_\tau 1\diff u = T-\tau$, hence $v^g_{N-1} = T \,/\,N$. 
    \item Linear $g_t^2 = 0.1 + 19.9 \, t$ giving $v^g_\tau = \int^T_\tau g_{T-u}^2 \diff u = 0.1 \, (T-\tau) + 9.95 \, (T-\tau)^2$, hence $v^g_{N-1} = 0.1 \, T \,/\,N + 9.95 \, (T \,/\,N)^2$.
    \item Linear $g_t^2 = 2 \, t$ giving $v^g_\tau = (T-\tau)^2$, hence $v^g_{N-1} = (T \,/\,N)^2$.
    \item Geometric $g_t = \iota_{\min} \, (\iota_{\max} \,/\, \iota_{\min})^{t} \, \sqrt{2 \log (\iota_{\max} \,/\, \iota_{\min})}$ with $\iota_{\min} = 0.01$ and $\iota_{\max} = 50$~\citep[][Eq. 30]{Song2021scorebased}, giving $v^g_\tau = \iota_{\min}^2 \, (\iota_{\max} \,/\, \iota_{\min})^{2 \, (T-\tau)} - \iota_{\min}^2$, hence $v^g_{N-1} = \iota_{\min}^2 \, (\iota_{\max} \,/\, \iota_{\min})^{2 \, T \,/\,N} - \iota_{\min}^2$.
\end{itemize}
The region $(T\,/\,N)^{2\,H} + \frac{2^{2\,H+1}\,H}{c_H}\,\gamma \leq v^g_{N-1}$ is then computable as a function of $(T\,/\,N, H)$.

\section{Feynman--Kac tilting}
\label{app:feynman-kac}

\begin{lemma}[Fisher identity]
    \label{lemma:fisher}
    Let $X$ and $R$ be two independent random variables with densities $p_X$ of $X$ under measure $\bbP$, respectively. 
    Define $Z = X + R$ with density $p_Z$, and a likelihood $\Lambda > 0$ with $\expec_\bbP{\Lambda \cond X, R} = \phi(X)\,f(R)$. 
    Define change of measure $\diff\bbQ\,/\diff\bbP \propto \Lambda$, then
    \begin{equation}
        \grad_Z\log\bigl(p_z(z) \expec_\bbP{\Lambda \cond Z=z}\bigr) = \expec_\bbQ{\grad\log p_X(X) + \grad\log\phi(X) \cond Z=z}.
    \end{equation}
\end{lemma}
\begin{proof}
    The lemma is exactly an application of the classical Fisher's score identity, where one can compute the likelihood score with a posterior expectation. 
    See also~\citet[][Eq. 3]{Wu2025rev} for the same usage.
\end{proof}

\begin{lemma}[Isserli--Stein]
    \label{lemma:stein}
    Let $\xi, Y_1, Y_2, \ldots, Y_n \in\R^d$ be jointly Gaussian distributed and $\expec{\xi} = 0$. 
    Then for any continuously differentiable function $F\colon\R^{n\times d}\to\R$ we have 
    \begin{equation}
        \expec{\xi \, F(Y_1, Y_2, \ldots, Y_n)} = \sum_{i=1}^n \cov{\xi, Y_i} \expec{\grad_i F(Y_1, Y_2, \ldots, Y_n)}.
    \end{equation}
\end{lemma}
The Stein's lemma above is a special case of the celebrated integration-by-part formula for Gaussian path, see, \citet[][Lemma 1.2.1]{Nualart2006} and see~\citet{Decreusefond1999} for the fractional setting specifically.
But to avoid infinite-dimensional analysis and Malliavin calculus, we intentionally used this discrete version. 
This lemma has also been stated and proved in~\citet[][Lemma 7.2.4]{Vershynin2026}. 

\subsection{Proof of Theorem~\ref{thm:volterra-fk}}
\label{app:proof-volterra-fk}
\begin{proof}
Recall the theorem setup. 
\begin{equation*}
    \radonnikodym{\bbQ}{\bbP}\Big|_{\calG_T} \coloneqq \frac{\Lambda}{\expec_\bbP{\Lambda}}, \quad \Lambda \coloneqq \exp\biggl(-\int^T_0 \psi_s(Y_s) \diff s\biggr)\,\phi_T(Y_T), \quad \expec{\Lambda}< \infty.
\end{equation*}
\begin{equation*}
    \begin{split}
        \Psi_\tau &\coloneqq \expecbigg_\bbQ{K(T, \tau) \, \grad\log\rho_T(Z_T) + K(T, \tau)\, \grad\log \phi_T(Y_{T}) - \int^{T}_\tau K(u, \tau) \, \psi_u'(Y_u) \diff u \condBig \calG_\tau}. \\
        W^\Lambda_\tau &\coloneqq \overline{W}_\tau + \int^\tau_0 \Psi_s \diff s. 
    \end{split}
\end{equation*}
The overall goal is to show that $W^\Lambda$ is a $(\bbQ, \calG)$-Brownian motion. 
In principle this can be proved via Clark--Ocone formula, but we will use a finite-dimensional analogue instead for simplicity. 
To show the desired result, we first aim at showing the martingale property
\begin{equation}
    \expecbig_\bbQ{(W^\Lambda_{\tau+\Delta} - W^\Lambda_\tau)\,A}
\end{equation}
for all bounded and $\calG_\tau$-measurable random variable $A$ (e.g., $\indicator$), and times $0\leq \tau < \tau + \Delta \leq T$. 
Define an orthogonalising Gaussian random variable
\begin{equation}
    \begin{split}
        \xi &\coloneqq \overline{W}_{\tau+\Delta} - \overline{W}_\tau - \covbig{\overline{W}_{\tau+\Delta} - \overline{W}_\tau, \overline{B}_T}\,\cov{R_T}^{-1}\,R_T \\
        &= \overline{W}_{\tau+\Delta} - \overline{W}_\tau - \int_\tau^{\tau+\Delta}K(T,s)\diff s \,v_T^{-1}\,R_T.
    \end{split}
\end{equation}
so that $\xi$ is independent of $\overline{B}_T$ (cf. Equation~\eqref{equ:v}). 
Recall $Y_0 = X_0 + \overline{B}_T$, so $\xi$ is independent of $\calG_\tau \vee \sigma(X_0)$ too. 
Using $\xi$ gives
\begin{equation}
    \expecbig_\bbP{(\overline{W}_{\tau+\Delta} - \overline{W}_\tau)\,\Lambda \, A} = \expec{\xi \, \Lambda \, A} + \int_\tau^{\tau+\Delta}K(T,s)\diff s \, v_T^{-1} \expec{R_T \, \Lambda \, A}.
    \label{equ:app-fk-proof-martingale-goal}
\end{equation}
For the first term above, now recall that $\Lambda$ is a functional $Y_{[0:T]} \mapsto F(Y_{[0:T]})$, and that $D$ is an arbitrary $\calG_\tau$-measurable. 
We can reparametrise $\Lambda$ in a way that it becomes a non-linear functional in some Gaussian random variables jointly distributed with $\xi$, then apply Stein's lemma on $F$. 
To do this with finite-dimensional calculus, choose time partition $\calP_n \coloneqq \lbrace 0 =u_0 < u_1 < \cdots < u_n=T\rbrace$ and define
\begin{equation}
    \Lambda_n(y_1, y_2, \ldots, y_n) \coloneqq \exp\Bigl(-\sum_{i=1}^n \psi_{u_i}(y_i)\,\delta_i\Bigr) \, \phi_{u_n}(y_n), \quad \delta_i = u_i - u_{i-1}. 
\end{equation}
Recall again that $Y_u = Y_0 - \overline{B}_u = X_0 + Q_u + R_u - \overline{B}_u$. 
The reparametrisation that makes Stein's lemma applicable on  $\expec{\xi \, \Lambda}$ is conditioning on the filtration $\calH_\tau\coloneqq \calG_\tau \vee \sigma(X_0) = \calF_\tau \vee \sigma(R_\tau) \vee \sigma(X_0)$, so that $\expec{\xi \, \Lambda \, A} = \expecbig{\expec{\xi \, \Lambda \cond \calH_\tau} \, A}$, where $A$ is $\calH_\tau$-measurable because $\calG_\tau \subset \calH_\tau$. 
By Stein's lemma~\ref{lemma:stein} we have
\begin{equation}
    \expecbig{\xi \, \Lambda_n(Y_{u_1}, Y_{u_2}, \ldots, Y_{u_n}) \cond \calH_\tau} = \sum_{i=1}^n \cov{\xi, Y_{u_i} \cond \calH_\tau} \expec{\grad_i\Lambda_n(Y_{u_1}, Y_{u_2}, \ldots, Y_{u_n}) \cond \calH_\tau}.
\end{equation}
Now to tackle the $\cov{\xi, Y_{u_i} \cond \calH_\tau}$ part above, note that 
\begin{equation}
    \begin{split}
        Y_u - \expec{Y_u \cond \calH_\tau} &= -\overline{B}_u + \expec{\overline{B}_u \cond \calH_\tau} = -\overline{B}_u + \expec{\overline{B}_u \cond \calF_\tau \vee \sigma(R_\tau)} \\
        &=-\int^u_0 K(u, s) \diff \overline{W}_s + \int^\tau_0 K(u, s)\diff \overline{W}_s + \expecBig{\int^u_\tau K(u, s) \diff \overline{W}_s \condbig R_\tau}
    \end{split}
\end{equation}
is a Gaussian random variable jointly distributed with $\xi$. 
It is further independent of $R_\tau$ since $\covbig{Y_u - \expec{Y_u \cond \calH_\tau}, R_\tau} = 0$. 
Therefore,
\begin{equation}
    \begin{split}
        \cov{\xi, Y_{u} \cond \calH_\tau} &= \expecbig{\xi \, (Y_u - \expec{Y_u \cond \calH_\tau}) \cond \calH_\tau} = \expecbig{\xi \, (Y_u - \expec{Y_u \cond \calH_\tau})} \\
        &=\expec{\xi \, Y_u} = \cov{\xi, Y_u} = \cov{\xi, Y_0 - \overline{B}_u} = -\cov{\xi, \overline{B}_u} \\
        &= 
        \begin{cases}
            0, & u \leq \tau, \\
            -\int^{\min(u, \tau+\Delta)}_\tau K(u, s) \diff s, & u > \tau.
        \end{cases}
    \end{split}
\end{equation}
Now by combining the gradient part
\begin{equation}
    \grad_i \Lambda_n = 
    \begin{cases}
        -\Lambda_n \,\grad \psi_{u_i}(y_i) \, \delta_i, & i\neq n, \\
        -\Lambda_n \,\grad \psi_{u_i}(y_i) \, \delta_i + \Lambda_n \grad\log\phi(y_n), &i=n,
    \end{cases}
\end{equation}
which we shorthand $\Lambda_n = \Lambda_n(Y_{u_1}, Y_{u_2}, \ldots, Y_{u_n})$ for simplicity, 
we then have 
\begin{equation}
    \begin{split}
        \lim_{\abs{\calP_n}\to0}\expecbig{\expec{\xi \, \Lambda_n \cond \calH_\tau} \, A} &= \lim_{\abs{\calP_n}\to0}\expecBigg{\sum_{i=1}^n \cov{\xi, Y_{u_i} \cond \calH_\tau} \expec{\grad_i \Lambda_n \, A\cond \calH_\tau}} \\
        &=\lim_{\abs{\calP_n}\to0}\expecBigg{\expecbigg{\sum_{i=1}^n \cov{\xi, Y_{u_i} \cond \calH_\tau} \, \grad_i\Lambda_n \, A \condBig \calH_\tau}} \\
        &= \lim_{\abs{\calP_n}\to0}\expecbigg{\sum_{i=1}^n \cov{\xi, Y_{u_i} \cond \calH_\tau} \, \grad_i\Lambda_n \, A}.
    \end{split}
\end{equation}
Now due to the assumptions on $(\psi, \phi)$ we can apply DCT and get 

\begin{equation}
    \begin{split}
        &\lim_{\abs{\calP_n}\to0}\expecbig{\expec{\xi \, \Lambda_n \cond \calH_\tau} \, A}\\
        &= \expecbigg{A\cov{\xi, Y_T \cond \calH} \, \Lambda\, \grad\log\phi(Y_{T}) - A\int_0^{T} \cov{\xi, Y_u \cond \calH} \, \Lambda \, \grad \psi_u(Y_u) \diff u} \\
        &= \expecbigg{-A \int^{\tau+\Delta}_\tau K(T, s)\diff s \,\Lambda \, \grad\log\phi(Y_{T}) \\
            &\qquad+ A \int_\tau^{T} \int_\tau^{\min(u, \tau+\Delta)} K(u, s)\diff s \, \Lambda \,\grad \psi_u(Y_u) \diff u} \\
    \end{split}
\end{equation}
For the last integral above, we need to re-organise it to $\int_\tau^{\tau+\Delta}$ which we obtain by
\begin{equation*}
    \begin{split}
        &\int_\tau^{T} \int_\tau^{\min(u, \tau+\Delta)} K(u, s) \, \Lambda \,\grad \psi_u(Y_u) \diff s\diff u \\
        &= \int_\tau^{\tau+\Delta} \int_\tau^{u} K(u, s) \, \Lambda \,\grad \psi_u(Y_u) \diff s\diff u + \int_{\tau+\Delta}^{T} \int_\tau^{\tau+\Delta} K(u, s) \, \Lambda \,\grad \psi_u(Y_u) \diff s\diff u \\
        &=\int_\tau^{\tau+\Delta} \int_\tau^{\tau+\Delta} K(u, s) \, \Lambda \,\grad \psi_u(Y_u) \,\indicator_u(s)\diff s\diff u + \int_\tau^{\tau+\Delta} \int_{\tau+\Delta}^{T}  K(u, s) \, \Lambda \,\grad \psi_u(Y_u) \diff s\diff u \\
        &= \int_\tau^{\tau+\Delta} \int_s^{\tau+\Delta} K(u, s) \, \Lambda \,\grad \psi_u(Y_u) \,\indicator_u(s)\diff s\diff u + \int_\tau^{\tau+\Delta} \int_{\tau+\Delta}^{T}  K(u, s) \, \Lambda \,\grad \psi_u(Y_u) \diff s\diff u \\
        &= \int_\tau^{\tau+\Delta} \int^T_s K(u, s) \, \Lambda \,\grad \psi_u(Y_u) \diff s \diff u
    \end{split}
\end{equation*}
Combining the results so far we arrive at 
\begin{equation*}
    \expec{\xi\,\Lambda \, A} = \expecbigg{-A \, \Lambda \, \grad\log\phi(Y_{T})\int^{\tau+\Delta}_\tau K(T, s)\diff s  + A \int_\tau^{\tau+\Delta} \int^T_s K(u, s) \, \Lambda \,\grad \psi_u(Y_u) \diff s \diff u}.
\end{equation*}
For the second term in Equation~\eqref{equ:app-fk-proof-martingale-goal}, it is immediately obtained via Tweedie's formula as in Equation~\eqref{equ:g-z-tweedie}:
\begin{equation*}
    \expec{R_T \, \Lambda \, A} = \expecbig{\expec{R_T \cond G_T} \, \Lambda \, A} = \expec{-v_T \,\grad\log\rho_T(Z_T) \, \Lambda \, A}.
\end{equation*}
Therefore,
\begin{equation*}
    \expecbig_\bbP{(\overline{W}_{\tau+\Delta} - \overline{W}_\tau)\,\Lambda \, A} = \expec{\xi \, \Lambda \, A} + \int_\tau^{\tau+\Delta}K(T,s)\diff s \, v_T^{-1} \expec{R_T \, \Lambda \, A} = \expec{\Lambda \, A\, \overline{\Psi}}
\end{equation*}
with 
\begin{equation*}
    \begin{split}
        \overline{\Psi} &= -(\grad\log\phi(Y_T) + \grad\log\rho_T(Z_T))\int^{\tau+\Delta}_\tau K(T, s)\diff s + \int_\tau^{\tau+\Delta} \int^T_s K(u, s) \,\grad \psi_u(Y_u) \diff s \diff u
    \end{split}
\end{equation*}
By change-of-measure, 
\begin{equation*}
    \begin{split}
        \expecbig_\bbQ{(\overline{W}_{\tau+\Delta} - \overline{W}_\tau) \, A} &= \frac{\expecbig_\bbP{(\overline{W}_{\tau+\Delta} - \overline{W}_\tau) \, \Lambda \, A}}{\expec_\bbP{\Lambda}} = \expec_\bbQ{A \, \overline{\Psi}} \\
        &= \expecbigg{A\,\int_\tau^{\tau+\Delta}-\Psi_u \diff u},
    \end{split}
\end{equation*}
and hence
\begin{equation*}
    \expecbig_\bbQ{(W^\Lambda_{\tau+\Delta} - W^\Lambda_\tau) \, A} = 0
\end{equation*}
for all bounded $\calG_\tau$-measurable $A$, hence $\expecbig_\bbQ{W^\Lambda_{\tau+\Delta} \cond \calG_\tau} = W_\tau^\Lambda$ which is a $(\bbQ, \calG_\tau)$-martingale. 
It is easy to check that the drift $\int^\tau_0 \Psi_s \diff s$ has finite variation under the potential functions' assumptions, thus $W^\bbQ_\tau$ is of quadratic variation $\tau$. 
Finally, $\bbQ$ is a $(\bbQ, \calG_\tau)$-Brownian motion by L\'{e}vy characterisation. 
Substituting the change-of-Brownian back to the identity $Y_\tau = Y_0 - \int^\tau_0 K(\tau, s) \diff \overline{W}_s$ and $Z_\tau = Y_0 - \int^\tau_0 K(T, s) \diff \overline{W}_s$ arrives at the results.

For notation simplicity of the proof above, we have implicitly used a $T_- < T$, e.g., $\Lambda  = \exp\bigl(-\int^{T_-}_0 \psi_s(Y_s)\diff s\bigr)\,\phi_T(Y_{T_-})$.
This is to avoid the problem that at $\tau=T$ we have $v_T=0$. 
The same result holds for $T_- \to T$ by DCT thanks to the assumptions. 
\end{proof}

It is worth remarking a possible alternative proof approach used in~\citet{Viens2019}. 
Recall that the $Y$ path is merely a deterministic transformation of $Z$ path, thus the potential $\Lambda$ essentially takes on the Markovian path but in a functional way, that is, $\psi_\tau(Y_\tau)$ is a functional of $Z_{[0,\tau]}$.
The classical It\^{o}--Girsanov type of routine may still be possible by using their functional version developed by~\citet[][Sec. 3 and 4]{Viens2019}.

\subsection{Computations for Feynman--Kac tilted Volterra diffusion models}
\label{app:fk-computation}

\begin{algorithm2e}[t!]
    \SetAlgoLined
    \DontPrintSemicolon
    \KwInputs{(Pre-trained) score $s$ as in Corollary~\ref{corrollary:reuse-ve}, time grid $0 = \tau_0 < \tau_1 < \cdots < \tau_N = T$, number of samples $J$}
    \KwOutputs{Weighted paths $\lbrace (w^j_N, Y_0^j, Y_1^j, \ldots, Y_N^j) \rbrace_{j=1}^J$}
    Pre-compute a triangular matrix $\lbrace V_{i, j}\colon i=1,2,\ldots,N, j=1,2,\ldots, i \rbrace $\;
    $Z_0^j \sim \pi_{\mathrm{ref}} = \int \mathsf{N}(x_0, v_0) \diff \pi(x_0)$ \tcp*{For $j=1,2,\ldots, J$}
    $w_0^j \gets 1 \, / \, J$ \tcp*{For $j=1,2,\ldots, J$}
    \For{$k=1, 2, \ldots, N$}{%
        Resample $\{ (w_{k-1}^j, Z_{0:k-1}^j) \}_{j=1}^J$ if needed \;
        $Z_{k}^j \sim \mathsf{N}(Z_{k-1}^j + s(Z_{k-1}^j, v_{k-1}) \, V_{N, k}, V_{N, k})$ \tcp*{For $j=1,2,\ldots, J$}
        $Y_k^j \gets Z_0^j + \sum_{i=1}^k \sqrt{V_{k, i} \, /\, V_{N, i}} \, (Z_i^j - Z_{i-1}^j)$ \tcp*{For $j=1,2,\ldots, J$}
        \eIf{$k=N$}{%
            $\overline{w}_k^j \gets w_{k-1}^j \exp(-\psi_k(Y_k^j) \, (\tau_k-\tau_{k-1}))\,\phi_N(Y_N^j)$\tcp*{For $j=1,2,\ldots, J$}
        }{%
            $\overline{w}_k^j \gets w_{k-1}^j \exp(-\psi_k(Y_k^j) \, (\tau_k-\tau_{k-1}))$\tcp*{For $j=1,2,\ldots, J$}
        }
        $w^j_k \gets \overline{w}_k^j \, / \sum_{i=1}^J \overline{w}_k^i$ \tcp*{For $j=1,2,\ldots, J$}
    }
    \caption{Bootstrap SMC for sampling the Feynman--Kac tilt in Theorem~\ref{thm:volterra-fk}}
    \label{algo:fk-bootstrap}
\end{algorithm2e}

The bootstrap version of SMC for simulating Theorem~\ref{thm:volterra-fk} is given in Algorithm~\ref{algo:fk-bootstrap}. 
To enable better proposal other than using the prior diffusion, we need to approximate $\Psi$ in Theorem~\ref{thm:volterra-fk} more properly.
Recall
\begin{equation*}
    \Psi_s \coloneqq \expecbigg_\bbQ{K(T, s) \, \bigl(\grad\log\rho_T(Z_T) + \grad\log \phi_T(Y_{T})\bigr) - \int^{T}_s K(u, s) \, \grad\psi_u(Y_u) \diff u \condBig \calG_s}.
\end{equation*}
There are a few ways to approximate the conditional expectation above. 
The first and most obvious, is by applying Jensen
\begin{equation*}
    \Psi_s \approx K(T, s) \bigl(\grad\log\rho_T(\expec{Z_T \cond \calG_s}) + \grad\log \phi_T(\expec{Y_{T} \cond \calG_s})\bigr) - \int^{T}_s K(u, s) \, \grad\psi_u(\expec{Y_u \cond \calG_s}) \diff u,
\end{equation*}
where the conditional expectations above are under $\bbQ$. 
This asks to predict for the future $(Z, Y)$ mean trajectories based on the information up to $\calG_s$. 
However, the expectations are under the posterior $\bbQ$ which is intractable. 
It is possible to further approximate them with the prior, for instance, $\expec_\bbQ{Z_T \cond \calG_s} \approx \expec_\bbP{Z_T \cond \calG_s}$, but the approximation error can be especially large at $s \ll T$. 
The problem of this approximation is that it ignore the gradients through the conditional expectation unlike what a full DPS approximation~\citep{Chung2023diffusion} does. 
Although some applications suggest that this neglect is sometimes acceptable~\citep{Ye2024}, they need to be carefully compensated at a tuned guidance strength. 
An approximation closer to the DPS framework is derived as follows:
\begin{equation}
    \begin{split}
        \Psi_s &= K(T, s) \expec_\bbQ{\grad\log\rho_T(Z_T) + \grad\log \phi_T(Y_{T}) \cond \calG_s} - \int_s^T K(u, s)\expec_\bbQ{\grad\psi_u(Y_u) \cond \calG_s} \diff u \\
        &= K(T, s) \bigl( \grad\log\rho_s(Z_s) + \grad_{z_s} \log \expec_\bbP{\Lambda \cond \calG_s} \bigr) - \int_s^T K(u, s)\expec_\bbQ{\grad\psi_u(Y_u) \cond \calG_s} \diff u \\
        &\approx K(T, s) \bigl( \grad\log\rho_s(Z_s) + \grad_{z_s}\log\phi_T(\expec_\bbP{Y_T \cond \calG_s}) - \int_s^T \grad_{z_s}\psi_u(\expec_\bbP{Y_u \cond \calG_s})\diff u \bigr) \\ 
        &\quad -\int_s^T K(u, s)\grad\psi_u(\expec_\bbP{Y_u \cond \calG_s}) \diff u,
    \end{split}
\end{equation}
where the second line above is obtained via Fisher's identity in Lemma~\ref{lemma:fisher}:
\begin{equation}
    \grad_{z_s} \log \bigl( \rho_s(Z_s) \expec_\bbP{\Lambda \cond \calG_s} \bigr) = \expec_\bbQ{\grad\log\rho_T(Z_T) + \grad\log\phi_T(Y_T) \cond \calG_s}.
\end{equation}
In the equations above, by $\grad_{z_s}$ we mean that the differentiation takes only through the terminal value $Y_T$. 
For instance, $\grad_{z_s} \expec_\bbP{Y_T \cond \calG_s} = \grad_{z_s}(z_s \mapsto z_s + v_s\, \grad\log \rho_s(z_s))$.

\section{Experiment settings}
\label{app:experiment}
In this section we detail the experiment settings. 
All implementations are done in JAX. 

\subsection{Checkerboard experiments}
\label{app:checkerboard}
The checkerboard distribution at $d=2$ is defined by a mixture of uniform distributions
\begin{equation*}
    \pi^\mathsf{c}(x) \propto\sum_{i,j=1}^{4} \mathsf{Unif}_{[\frac{\sqrt{3}}{2}\,(i-3), \frac{\sqrt{3}}{2}\,(i-2)]\times[\frac{\sqrt{3}}{2}\,(j-3), \frac{\sqrt{3}}{2}\,(j-2)]}(x) \, \indicator_{i+j = \mathrm{even}}(x).
\end{equation*}
The extension to even $d$ is defined by product $\pi(x)\propto \pi^{\mathrm{c}}(x_1, x_2) \, \pi^{\mathrm{c}}(x_3, x_4) \, \cdots \, \pi^{\mathrm{c}}(x_{d-1}, x_d)$, where the off-checkerboard dimensions are independent, for instance, coordinates $x_2, x_3$ are independently uniformly distributed on $[-\sqrt{3}, \sqrt{3}]^2$. 

\begin{figure}[t!]
    \centering
    \includegraphics[width=.99\linewidth]{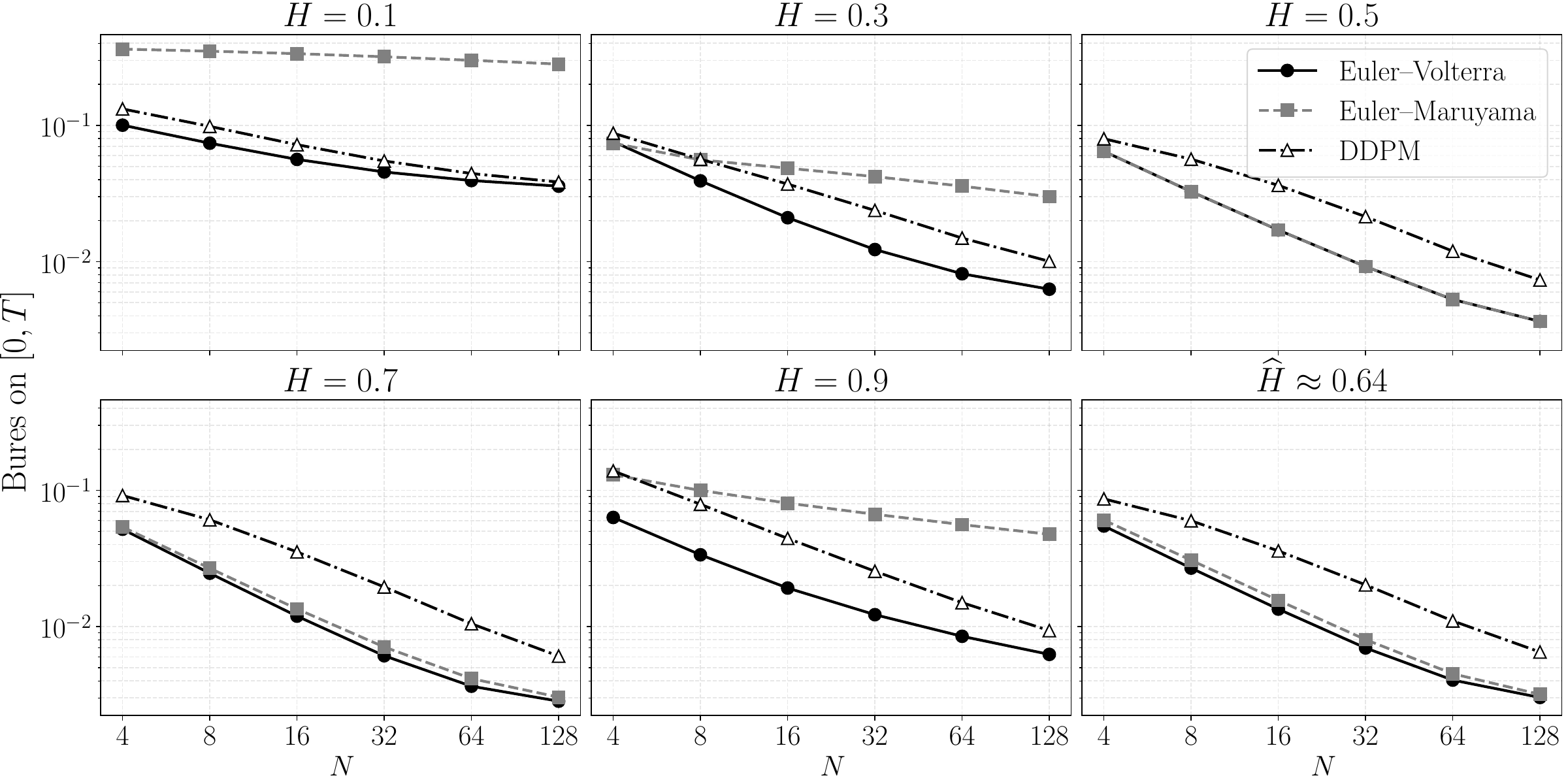}
    \caption{Integration errors measured by taking the Bures distance between the approximate and true path distributions of $Y_{[0, T]}$. 
        We see that Euler--Maruyama is in general the worst for $H$ in the rough and smooth regimes, but performs in line with Euler--Volterra when $H\approx 0.5$. 
        Also, the Euler--Volterra and DDPM integrators perform closer than that of the marginal errors in Figure~\ref{fig:integrator-compare} when $H=0.1$. }
    \label{fig:integrator-compare-joint-path}
\end{figure}

For this checkerboard model, we use two error metrics. 
The first is sliced Wasserstein distance (SWD) using Euclidean norm and random projection. 
This measures in average how the generative samples approximate the true distribution samples.
To incorporate the checkerboard structure of this particular model, we also use a 2D total variation metric
\begin{equation*}
    \frac{1}{2} \Bigl(\sum_{i,j=1}^{16} \absbig{\widehat{P}_{i, j} - P_{i, j}} + 1 - \sum_{i,j=1}^{16} \widehat{P}_{i,j}\Bigr),
\end{equation*}
where we discretise the checkerboad with $16\times 16$ uniform blocks, and $P_{i, j}$ stands for the true probability at block $(i, j)$ which is $P_{i, j} = 1 \, / \, 128$ if $(i, j)$ gives black otherwise $0$. 
The $\widehat{P}_{i, j}$ stands for the approximate probability at the block computed by 2D histogram. 
The TV error has an additional term $1 - \sum_{i,j=1}^{16} \widehat{P}_{i,j}$ to measure the samples that falls outside of the checkerboard.
This TV error is useful to test if generative samples preserves the uniform grids geometry and is sensitive to samples falling inside or outside of the black grids.
We then apply the TV error pairwise for even $d$ and average the results across the pairs. 

The noise schedulers we use here are the same as in Section~\ref{app:admissible-region-plot-details}, except that they are multiplied with a scaling factor so that their initial variance $v_0$ are unified. 
For integrator comparison experiments in Section~\ref{sec:exp-integrators} we use $\pi_{\mathrm{ref}} = \mathsf{N}(0, v_0)$, while for the generative sampling comparison in Section~\ref{sec:exp-checkerboard-samples} we use $\pi_{\mathrm{ref}} = \mathsf{N}(0, \varr{\pi} + 16)$ which reflects real generative sampling settings.

When using the Riemann--Liouville kernel with linear scheduler, we approximate the variance $\int^T_\tau \varphi(T, s)^2 \diff s$ by tanh-sinh quadrature with 129 nodes. 

\section{Declaration of AI usage}
The idea, problem formulation, and development of the main results are independent of generative AI. 
AI models were not asked to generate the first technical note and the first draft, and we have made these two documents publicly available at \url{https://github.com/zgbkdlm/vdiff-paper}. 
We also declare that AI models have not even been asked to revise the language (e.g., grammar, wording, narratives, and structure) of the paper.
All characters came from and are written by the authors.

The part that we incorporated AI models are as follows. 
Prior to the draft, we have used AI to search for existing results including proof techniques and related work as a search engine. 
During this process, the AI models were not provided with the context of the specific problems considered here.
As an example, we asked ChatGPT to show existing approaches for proving Feynman--Kac path potential with non-semimartingale processes in general. 
The model suggested the Clark--Ocone formula in~\citet{Nualart2006}, which inspired us, but we proved Theorem~\ref{thm:volterra-fk} independently by a much easier routine instead.
After the first draft has been made, we have prompted Claude Code to act as a reviewer to provide feedback and find technical errors, and we have incorporated the feedback that we agree.
Claude Code has been used to assist in coding and calculus, specifically, 1) the routinary calculus in Section~\ref{app:riemann-lin-geo-scheduler} was facilitated by \texttt{sympy} symbolic computation, 2) performing unit tests of implemented algorithms, 3) improving \texttt{matplotlib} codes for better visualisation, 4) and bash scripting for running experiments in a computation cluster. 



\noindent

\vskip 0.2in
\bibliography{refs}

\end{document}